\documentclass[10pt,twocolumn,letterpaper]{article}
\usepackage[pagenumbers]{cvpr}
\usepackage{url}
\usepackage{xcolor}
\usepackage{graphicx}
\usepackage{booktabs}
\usepackage{siunitx}
\usepackage{multirow}
\usepackage{pifont}
\usepackage{float}

\definecolor{cvprblue}{rgb}{0.21,0.49,0.74}
\usepackage[breaklinks,colorlinks,allcolors=cvprblue]{hyperref}
\newcommand{\cmark}{\ding{51}}
\newcommand{\xmark}{\ding{55}}
\newcommand{\projectpageurl}{https://zhiyingdu.github.io/target-vla-page/}
\newcommand{\titlenote}[2]{%
    \begingroup
    \renewcommand{\thefootnote}{\ensuremath{#1}}%
    \footnotetext[0]{\thinspace#2}%
    \endgroup
}

\title{%
    \mbox{%
        \raisebox{\dimexpr(\fontcharht\font`T-\height)/2\relax}[0pt][0pt]{%
            \includegraphics[height=1.06em]{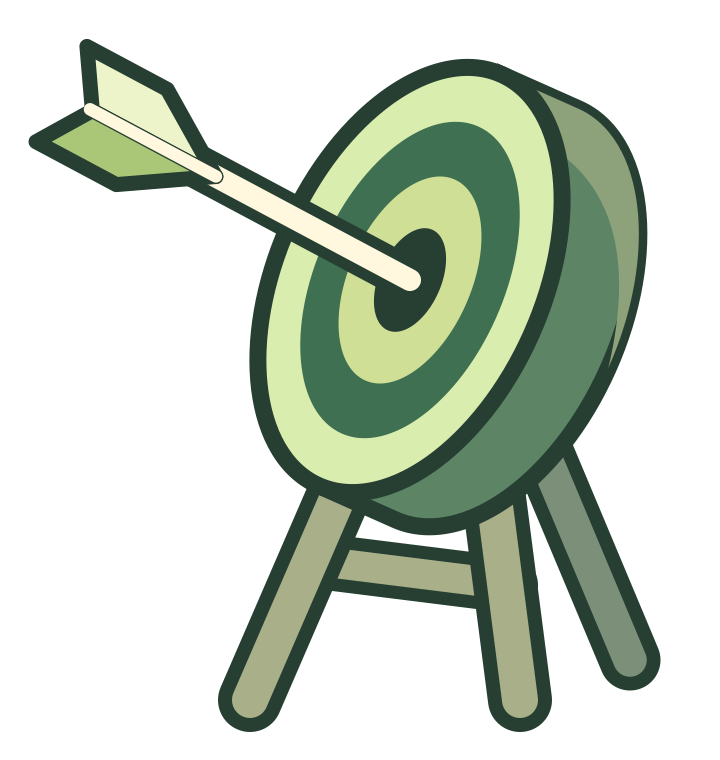}%
        }\kern.16em TARGET-VLA:%
    } Mask-Guided Visual Retrieval for Robotic Manipulation%
}

\author{
    Zhiying Du\textsuperscript{1\(\star\)}\quad
    Junke Wang\textsuperscript{1}\quad
    Yaobo Liang\textsuperscript{2}\quad
    Zhihao Sun\textsuperscript{1}\quad
    Jiaqi Leng\textsuperscript{1}\quad
    Haidong Cao\textsuperscript{1}\\[3pt]
    Chengtang Yao\textsuperscript{2}\quad
    Bei Liu\textsuperscript{2}\quad
    Ziyi Ye\textsuperscript{1}\quad
    Jiaolong Yang\textsuperscript{2\(\dagger\)}\quad
    Zuxuan Wu\textsuperscript{1\(\dagger\)}\\[5pt]
    {\normalsize\textsuperscript{1}Fudan University\quad
    \textsuperscript{2}Microsoft Research Asia}\\[4pt]
    {\normalsize\href{\projectpageurl}{Project Page}\textsuperscript{\(\ast\)}}
}
\hypersetup{
    pdftitle={TARGET-VLA: Mask-Guided Visual Retrieval for Robotic Manipulation},
    pdfauthor={Zhiying Du, Junke Wang, Yaobo Liang, Zhihao Sun, Jiaqi Leng, Haidong Cao,
        Chengtang Yao, Bei Liu, Ziyi Ye, Jiaolong Yang, Zuxuan Wu}
}

\makeatletter
\apptocmd{\@maketitle}{%
    \par\vspace{-8pt}\noindent
    \begin{minipage}{\textwidth}
        \centering
        \includegraphics[width=.94\linewidth]{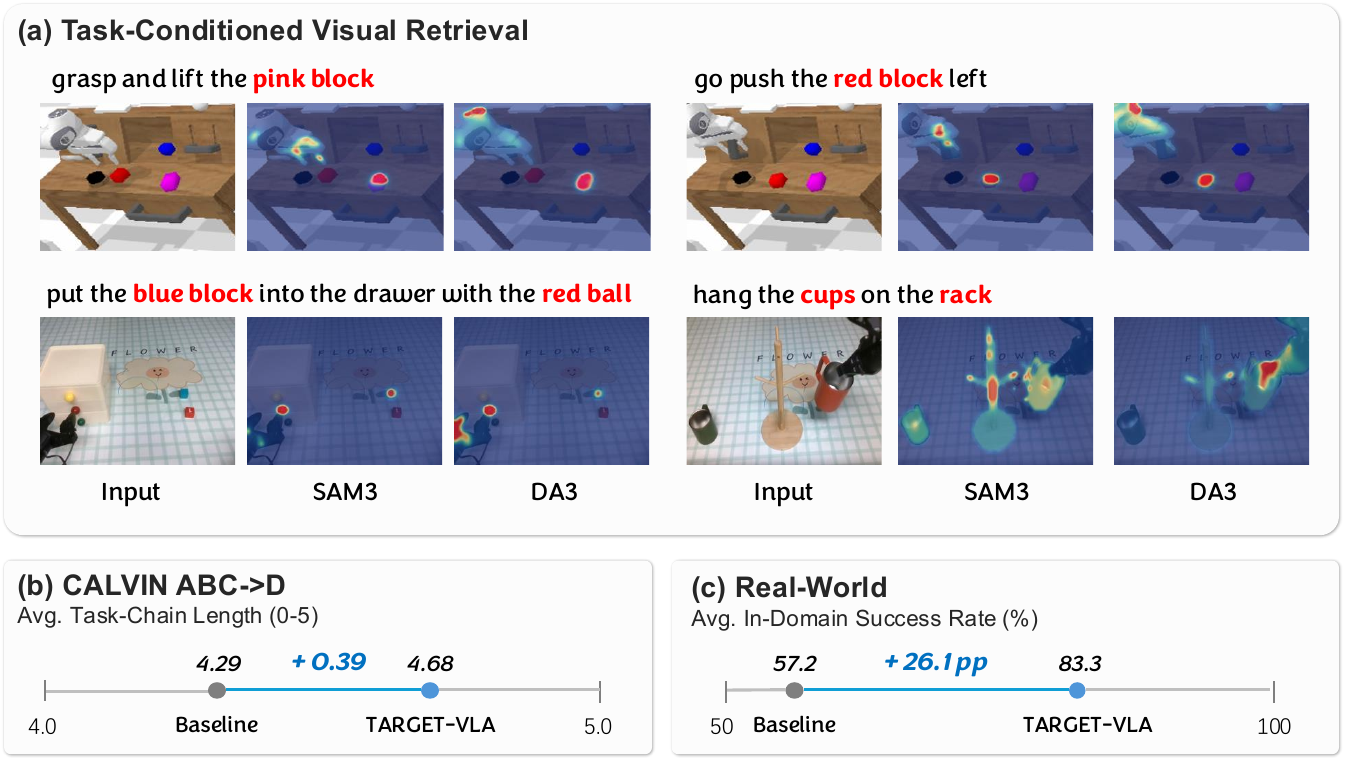}
        \captionsetup{hypcap=false}
        \captionof{figure}{%
            \textbf{Task-guided visual retrieval.}
            \textbf{(a)} Masks guide SAM3 and DA3 query-to-feature attention toward task objects and the end effector in CALVIN (top) and real-world tasks (bottom). Red text marks prompted objects.
            \textbf{(b,c)} Gains over Baseline are $0.39$ in CALVIN ABC$\rightarrow$D average task-chain length and $26.1$ percentage points in task-averaged success across three real-world in-domain tasks.
        }
    \label{fig:teaser}
    \end{minipage}
    \par\vspace{9pt}
}{}{%
    \PackageError{teaser}{Failed to patch title block}{}
}
\makeatother

\begin{document}
\brokenpenalty=10000
\widowpenalty=10000
\maketitle
\titlenote{\ast}{Open-source project; see our \href{\projectpageurl}{project page} for code and model.}
\titlenote{\star}{Work primarily done during internship at Microsoft Research}
\titlenote{\dagger}{Corresponding authors}

\begin{abstract}
Vision--language--action (VLA) policies can benefit from the fine-grained object-level and geometric information encoded by pretrained vision models. A key challenge is to retrieve information relevant to the current task and interaction from their dense, scene-wide representations. To address this challenge, we introduce \textbf{TARGET-VLA}, a vision--language--action (VLA)  framework that integrates dense visual features into action prediction through task-guided retrieval.
It adopts SAM3 to generate object and end-effector masks from text prompts.
A mask-guided query transformer (MGQT) uses the masks to guide aggregation of SAM3 segmentation and DA3 depth features.
Finally, an action expert combines the retrieved visual tokens with vision--language model (VLM) outputs to predict actions.
Without robot-action pretraining, TARGET-VLA achieves an average task-chain length of 4.68 on CALVIN ABC$\rightarrow$D and 88.8\% success in zero-shot transfer from LIBERO to LIBERO-Plus.
On three real-world manipulation tasks, it reaches 83.3\% task-averaged success, compared with 70.6\% for $\pi_{0.5}$.
Ablation studies further show that the complete MGQT interface outperforms unguided query retrieval and the evaluated pooling and query interfaces with mask inputs.
\end{abstract}

\section{Introduction}
\label{sec:intro}

Building on pretrained vision-language models (VLMs), vision-language-action (VLA) policies map visual observations and language instructions to robot actions~\citep{pi05,qwen_robotmanip}. While VLMs provide semantic representations, precise manipulation can also benefit from fine-grained object-level and geometric information~\citep{rvt2,3ddiffuser,same,GROOT}.
Therefore, recent work explore to enrich VLA perception through additional visual inputs~\citep{pointvla,geovla,deepvision_vla,roboground,peek} or representation alignment and attention supervision~\citep{spatial_forcing,sam3d,guidedvla}.

The visual regions relevant to action prediction depend on the task and ongoing interaction. Although foundation models for segmentation~\citep{sam3} and depth estimation~\citep{da3,vggt,moge} encode object structure and geometry across a scene, their dense feature maps do not by themselves specify where a policy should attend. For example, when pushing a block, the regions containing the block and the gripper shift across the feature maps as the interaction unfolds.

In this paper, we posit that pretrained visual knowledge can be adapted to manipulation through spatially guided retrieval. Dense features from different vision models capture distinct aspects of a scene but preserve spatial correspondence with the input image. Task-relevant regions can therefore guide spatial weighting within these feature maps, while the retrieval process is learned for action prediction and the visual encoders remain frozen.

Building on this idea, we introduce TARGET-VLA, a framework that retrieves frozen segmentation and depth representations through a Mask-Guided Query Transformer (MGQT). SAM3 generates soft masks from instruction-derived object prompts and a fixed end-effector prompt. MGQT converts these masks into additive biases on query-to-feature cross-attention logits, combining spatial guidance with feature-dependent attention. Its SAM3 branch aggregates features jointly over object and end-effector regions, while its DA3 branch uses separate entity streams for features and predicted depth before combining them into geometric tokens. The resulting SAM3 and DA3 tokens are concatenated with VLM and robot-state tokens to condition the action expert, which predicts action chunks.

We evaluate TARGET-VLA across five simulation benchmarks and three real-world manipulation tasks.
Without robot-action pretraining, TARGET-VLA reaches an average task-chain length of 4.68 on CALVIN ABC$\rightarrow$D and 88.8\% success in zero-shot transfer from LIBERO to LIBERO-Plus. These exceed the reported $\pi_{0.5}$ results by 0.55 in task-chain length and 3.1 percentage points in success, respectively. Across the three AgileX tasks, it achieves the highest observed success among the evaluated methods on each task, averaging 83.3\% versus 70.6\% for $\pi_{0.5}$. Figure~\ref{fig:teaser}(b,c) summarizes the gains over the baseline conditioned only on VLM and robot-state tokens. These gains extend to shifted object positions and fruit categories absent from the robot demonstrations. Interface ablations favor MGQT over unguided retrieval and query retrieval with mask inputs (Table~\ref{tab:calvin-ablation}). SAM3 and DA3 attention maps show retrieval from instruction-relevant regions (Figure~\ref{fig:teaser}(a)).

\textbf{Our contributions are summarized as follows.}

\begin{itemize}
    \item We use prompt-conditioned soft masks as additive cross-attention biases over frozen segmentation and depth features, combining spatial guidance with learned query-feature interactions during retrieval.

    \item We develop MGQT, a query-based interface that combines mask-guided segmentation retrieval with entity-type-specific geometric retrieval to form compact visual conditions for the TARGET-VLA action expert.

    \item We validate TARGET-VLA in simulation and on a physical robot, including zero-shot transfer and visual and object shifts, with controlled interface comparisons against unguided retrieval and query retrieval that concatenates masks with features.
\end{itemize}

\section{Related Work}

\paragraph{Vision--language--action policies.}
VLA policies map visual observations and language instructions to robot actions through discrete action-token prediction~\citep{g05,pi0fast,rt1,worldvla} or continuous generation with diffusion and flow matching~\citep{octo,pi0,liu2025rdt,cogact}.
Componentized architectures such as CogACT condition a diffusion action transformer on VLM outputs, separating multimodal understanding from action-sequence generation~\citep{cogact}.
Large-scale robot-data pretraining and cross-embodiment learning further improve transfer across tasks and platforms~\citep{pi05,gr00tn1_2025,xvla,qwen_robotmanip,himoe,qwen_vla,lingbotvla1,agibot,hyvla05,spirit_v15,zhang2026a1,internvlaa15,gr2,gr3}.
TARGET-VLA focuses on the conditioning interface, retrieving task-relevant object and geometric information from frozen vision encoders to complement the VLM representations used by the downstream action expert for action generation.

\begin{figure*}[t]
    \centering
    \includegraphics[width=\linewidth]{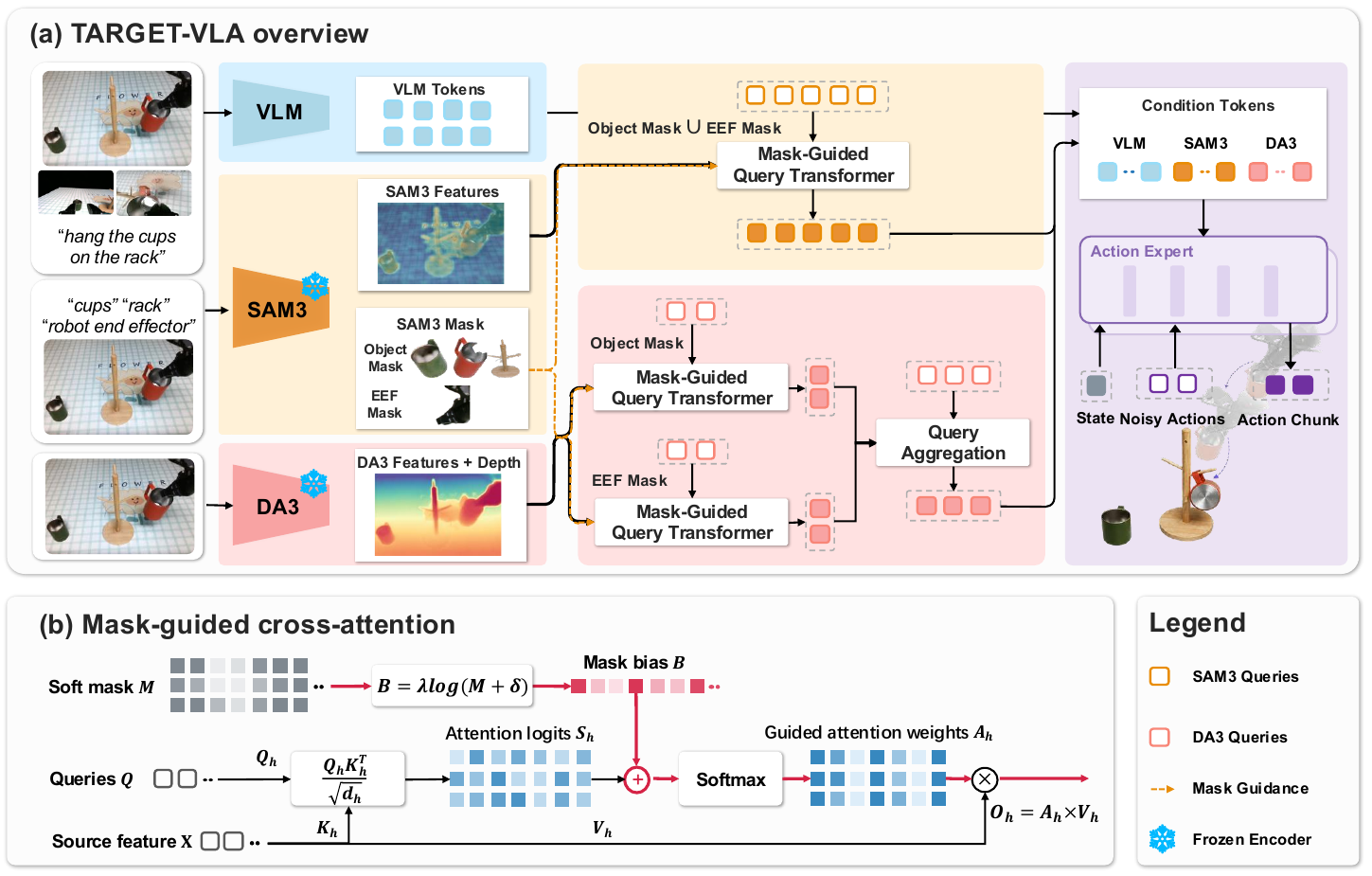}
    \caption{\textbf{Overview of TARGET-VLA.}
    \textbf{(a)} MGQT uses task-object and end-effector masks to retrieve compact visual tokens from frozen SAM3 and DA3 features. These tokens condition the action expert alongside VLM and robot-state tokens.
    \textbf{(b)} Schematic of mask-guided cross-attention, where an additive soft-mask bias guides query-to-feature attention before feature aggregation.}
    \label{fig:method-overview}
\end{figure*}

\paragraph{Visual representations for robot learning.}
Existing methods incorporate 3D, depth, point-cloud, multi-view, or pretrained geometric representations~\citep{3dvla,spatialvla,pointvla,geovla,depthvla,3dsvla,multiviewvla,gear_vla,evo0}, or learn spatial information through grounding, reconstruction, and distillation~\citep{st4vla,reconvla,track4action}.
Spatial Forcing and SAM3D-VLA use representation alignment, with task-aware object-centric supervision in the latter~\citep{spatial_forcing,sam3d}.
Task-relevant methods use object-centric representations, visual prompts, affordances, or inference-time guidance~\citep{GROOT,tracevla,coavla,think_proprioceptive,tag_vla}.
RoboGround~\citep{roboground} encodes object and placement masks through image inputs and a Grounded Perceiver, while PEEK~\citep{peek} constructs task-guided observations from predicted gripper paths and masking points.
At the feature interface, DeepVision-VLA~\citep{deepvision_vla} combines DINOv3 injection with action-guided pruning, V-Link~\citep{vlink} transfers VLM queries to the action expert, and GuidedVLA~\citep{guidedvla} combines object-attention and skill supervision with frozen depth features.
TARGET-VLA uses task-object and end-effector masks as attention biases when aggregating frozen segmentation and depth features.

\paragraph{Query-based vision transformer.}
Learned queries aggregate frozen visual features in BLIP-2's Q-Former~\citep{li2023blip2} and Flamingo's Perceiver Resampler~\citep{alayrac2022flamingo}.
Mask2Former restricts cross-attention with predicted binary masks~\citep{cheng2022mask2former}, and HODOR encodes objects with soft-masked attention~\citep{hodor}.
MGQT uses external, prompt-conditioned masks to retrieve compact tokens from frozen segmentation and depth features for action conditioning.

\section{Method}
\label{sec:method}

TARGET-VLA augments VLM conditioning with compact tokens retrieved from frozen segmentation and depth representations (Figure~\ref{fig:method-overview}).
Prompt-conditioned masks guide a segmentation branch that jointly aggregates features from the object and end-effector regions, and a depth branch that retrieves entity-type-specific features separately before aggregation.
We concatenate these tokens with VLM and robot-state tokens to condition the action expert.

\subsection{Problem Formulation}
\label{sec:problem-formulation}

A VLA policy models a conditional distribution over future robot actions, $\mathbf{A}_t \sim \pi_{\theta}(\cdot \mid \mathbf{o}_t)$. The action chunk $\mathbf{A}_t=[\mathbf{a}_t,\ldots,\mathbf{a}_{t+H-1}]\in\mathbb{R}^{H\times d_a}$ contains $H$ actions starting at control step $t$, each of dimension $d_a$. The observation $\mathbf{o}_t=(\mathcal{I}_t,\ell,\mathbf{s}_t)$ comprises images $\mathcal{I}_t=\{\mathbf{I}^{v}_t\}_{v=1}^{N_v}$ from $N_v$ cameras, a language instruction $\ell$, and robot state $\mathbf{s}_t$. The policy is learned from demonstration pairs $\mathcal{D}=\{(\mathbf{o}_t,\mathbf{A}_t)\}$.

\subsection{Complementary Visual Representations}
\label{sec:complementary-representations}

The VLM provides language-conditioned visual tokens, while SAM3 and DA3 supply complementary representations for mask-guided retrieval. The VLM processes all available camera views, whereas the frozen SAM3 and DA3 encoders process a single main-view image $\mathbf{I}^{m}_t\in\mathcal{I}_t$. We omit time indices for visual representations.

\paragraph{VLM tokens.}
The VLM jointly encodes the images and language instruction into contextualized tokens, $\mathbf{Z}_{\mathrm{vlm}}=E_{\mathrm{vlm}}(\mathcal{I},\ell)\in\mathbb{R}^{L_{\mathrm{vlm}}\times d_{\mathrm{cond}}}$, where $L_{\mathrm{vlm}}$ is the sequence length and $d_{\mathrm{cond}}$ is the shared token dimension.

\paragraph{SAM3 features and masks.}
Given task-object prompts $\mathcal{P}(\ell)$ extracted from instruction $\ell$ and a fixed end-effector prompt $p_{\mathrm{eef}}$, SAM3 produces dense features and soft masks: $(\mathbf{F}_{\mathrm{sam3}},\mathbf{M}_{\mathrm{eef}},\mathbf{M}_{\mathrm{obj}})=E_{\mathrm{sam3}}(\mathbf{I}^{m},\{p_{\mathrm{eef}}\}\cup\mathcal{P}(\ell))$. Here, $\mathbf{F}_{\mathrm{sam3}}\in\mathbb{R}^{H_s\times W_s\times d_s}$ denotes the dense SAM3 representation. The masks $\mathbf{M}_{\mathrm{eef}},\mathbf{M}_{\mathrm{obj}}\in[0,1]^{H_s\times W_s}$ correspond to the end-effector mask and the combined soft mask for the prompted task objects, respectively. The object mask is the pixelwise maximum over valid task-object masks. Prompt extraction and detection are detailed in Appendix~\ref{app:model-configuration}.

\paragraph{DA3 features and depth.}
DA3 processes the same image to produce depth-aware features $\mathbf{F}_{\mathrm{da}}\in\mathbb{R}^{H_d\times W_d\times d_d}$ and a log-depth estimate $\mathbf{D}\in\mathbb{R}^{H_d\times W_d}$, written as $(\mathbf{F}_{\mathrm{da}},\mathbf{D})=E_{\mathrm{da}}(\mathbf{I}^{m})$. Both outputs supply geometric information for retrieval by the learned queries.

\subsection{Mask-Guided Query Transformer}
\label{sec:focused-retrieval}

MGQT converts dense visual features into a fixed-size set of conditioning tokens through query-based aggregation. The query parameters are shared across observations, while the retrieved representations depend on the current visual features and instruction-derived masks. Feature-dependent attention and mask-derived spatial guidance jointly determine how source features contribute to each output token. The queries and retrieval projections are optimized jointly with the action expert under the action-prediction objective.

\paragraph{Mask-guided cross-attention.}
Let $\mathbf{Q}\in\mathbb{R}^{N\times d_{\mathrm{ret}}}$ denote $N$ learnable query tokens and $\mathbf{X}\in\mathbb{R}^{P\times d_{\mathrm{ret}}}$ the source tokens at $P$ spatial locations, where $d_{\mathrm{ret}}$ is the internal retrieval dimension. Each transformer block applies query self-attention, mask-guided cross-attention, and a feed-forward network, with pre-normalization and residual connections. For cross-attention head $h$, $\mathbf{Q}_h$ is projected from the updated queries, while $\mathbf{K}_h$ and $\mathbf{V}_h$ are projected from $\mathbf{X}$. The query--feature logits are $\mathbf{S}_h=\mathbf{Q}_h\mathbf{K}_h^\top/\sqrt{d_h}$, where $d_h$ is the head dimension. We resize the soft mask to the source grid and flatten it into $\mathbf{M}\in[0,1]^{1\times P}$. As shown in Figure~\ref{fig:method-overview}, the mask bias $\mathbf{B}=\lambda\log(\mathbf{M}+\delta)$ modifies the attention weights before feature aggregation:
\begin{equation}
    \mathbf{A}_h=\operatorname{softmax}\!\left(
        \mathbf{S}_h+\lambda\log(\mathbf{M}+\delta)
    \right),
    \label{eq:mask-guided-attention}
\end{equation}
where softmax operates over the $P$ source locations, $\lambda$ is a learned guidance strength, and $\delta>0$ ensures numerical stability. The bias is broadcast across queries and attention heads, and each head retrieves features as $\mathbf{O}_h=\mathbf{A}_h\mathbf{V}_h$. Thus, the masks adjust the spatial weighting without replacing the feature-dependent logits. The finite bias reweights source locations without explicitly excluding them. The guided operator is $\operatorname{QT}(\mathbf{Q},\mathbf{X};\mathbf{M})$. With $\mathbf{B}=\mathbf{0}$, we write $\operatorname{QT}(\mathbf{Q},\mathbf{X})$ for attention without mask guidance.
We learn one guidance scalar for the SAM3 branch and another shared by the two DA3 entity streams. An all-zero mask produces a spatially constant bias, leaving the attention distribution unchanged.

\paragraph{Mask-guided retrieval from SAM3 features.}
The SAM3 branch forms a joint summary of segmentation features for the prompted objects and end effector using a single set of learnable queries. We take the element-wise maximum, $\mathbf{M}_{\mathrm{sam3}}=\max(\mathbf{M}_{\mathrm{eef}},\mathbf{M}_{\mathrm{obj}})$, and apply it as guidance over SAM3 source tokens. These tokens are formed as
$\mathbf{X}_{\mathrm{sam3}}
=\operatorname{Flatten}(\phi_{\mathrm{sam3}}(\mathbf{F}_{\mathrm{sam3}}))
+\mathbf{E}_{\mathrm{sam3}}^{\mathrm{pos}}$,
where $\phi_{\mathrm{sam3}}$ is a lightweight MLP-based encoder
mapping each spatial feature to dimension $d_{\mathrm{ret}}$,
$\mathbf{E}_{\mathrm{sam3}}^{\mathrm{pos}}
\in\mathbb{R}^{P_s\times d_{\mathrm{ret}}}$
denotes the position embeddings added after projection,
and $P_s$ is the number of spatial tokens. $N_{\mathrm{sam3}}$ learnable queries
$\mathbf{Q}_{\mathrm{sam3}}$ retrieve a fixed-length
representation, which an output MLP $\psi_{\mathrm{sam3}}$
projects to $d_{\mathrm{cond}}$-dimensional conditioning tokens:
\begin{equation}
    \mathbf{Z}_{\mathrm{sam3}}
    = \psi_{\mathrm{sam3}}\!\left(
        \operatorname{QT}(\mathbf{Q}_{\mathrm{sam3}},
        \mathbf{X}_{\mathrm{sam3}};\mathbf{M}_{\mathrm{sam3}})
    \right).
    \label{eq:sam-retrieval}
\end{equation}

\paragraph{Mask-guided retrieval from DA3 features.}
To retain entity-type-specific geometric information before aggregation, the DA3 branch uses separate mask-guided retrieval streams for the objects and end effector. The two streams share the query-transformer parameters. Both retrieve from
$\mathbf{X}_{\mathrm{da}}
=\operatorname{Flatten}(\phi_{\mathrm{da}}(\mathbf{F}_{\mathrm{da}},\mathbf{D}))
+\mathbf{E}_{\mathrm{da}}^{\mathrm{pos}}$,
where the lightweight MLP-based encoder $\phi_{\mathrm{da}}$
maps the feature and log-depth at each of the $P_d$ spatial
locations to dimension $d_{\mathrm{ret}}$.
The position embeddings
$\mathbf{E}_{\mathrm{da}}^{\mathrm{pos}}
\in\mathbb{R}^{P_d\times d_{\mathrm{ret}}}$
are added after projection. For entity type $r\in\{\mathrm{eef},\mathrm{obj}\}$, an entity-type embedding $\mathbf{e}_r\in\mathbb{R}^{d_{\mathrm{ret}}}$ is added to shared learnable queries $\mathbf{Q}_{\mathrm{ent}}$, giving $\mathbf{Q}_r=\mathbf{Q}_{\mathrm{ent}}+\mathbf{e}_r$. We retrieve the entity tokens using the corresponding mask:
\begin{equation}
    \mathbf{U}_r
    = v_r\,\operatorname{QT}(
        \mathbf{Q}_r,
        \mathbf{X}_{\mathrm{da}};
        \mathbf{M}_r),
    \qquad
    r\in\{\mathrm{eef},\mathrm{obj}\}.
    \label{eq:da-entity-retrieval}
\end{equation}
The entity tokens $\mathbf{U}_r$ remain in the $d_{\mathrm{ret}}$-dimensional retrieval space. The binary indicator $v_r\in\{0,1\}$ sets the retrieved tokens to zero when SAM3 does not detect the corresponding entity. Appendix~\ref{app:model-configuration} specifies the threshold.

The first stage summarizes the object and end-effector regions separately. To fuse these entity summaries, the \emph{query aggregation} module in Figure~\ref{fig:method-overview} uses a second set of $N_{\mathrm{da}}$ learnable queries $\mathbf{Q}_{\mathrm{da}}$ to attend to their concatenated tokens, producing a fixed-size representation. These entity tokens no longer correspond one-to-one to image-grid locations, so this aggregation stage uses no spatial mask bias. An output MLP $\psi_{\mathrm{da}}$ projects the aggregated tokens to $d_{\mathrm{cond}}$-dimensional conditioning tokens:
\begin{equation}
    \mathbf{Z}_{\mathrm{da}}
    = \psi_{\mathrm{da}}\!\left(
        \operatorname{QT}(
            \mathbf{Q}_{\mathrm{da}},
            [\mathbf{U}_{\mathrm{eef}};
             \mathbf{U}_{\mathrm{obj}}])
    \right).
    \label{eq:da-retrieval}
\end{equation}
Here, $[\,;\,]$ denotes concatenation along the token dimension. After projection, we add a $d_{\mathrm{cond}}$-dimensional embedding of $[v_{\mathrm{eef}},v_{\mathrm{obj}}]$ to each token in $\mathbf{Z}_{\mathrm{da}}$ to convey detection status to the action expert. Token gating suppresses retrieved features from undetected entities before aggregation, while the validity embedding communicates their detection status to the action expert.

\subsection{Action Conditioning and Learning}
\label{sec:action-generation}

\paragraph{Action conditioning.}
The retrieved SAM3 and DA3 tokens complement the VLM and robot-state conditions supplied to the action expert. To distinguish the visual sources, we add learned modality embeddings $\mathbf{m}_r\in\mathbb{R}^{d_{\mathrm{cond}}}$, giving $\widetilde{\mathbf{Z}}_r=\mathbf{Z}_r+\mathbf{m}_r$ for $r\in\{\mathrm{vlm},\mathrm{sam3},\mathrm{da}\}$. With the robot state projected into $d_{\mathrm{cond}}$-dimensional tokens $\mathbf{Z}_{\mathrm{state}}$, the conditioning sequence is $\mathbf{C}=[\mathbf{Z}_{\mathrm{state}};\widetilde{\mathbf{Z}}_{\mathrm{vlm}};\widetilde{\mathbf{Z}}_{\mathrm{sam3}};\widetilde{\mathbf{Z}}_{\mathrm{da}}]$. The action expert jointly processes $\mathbf{C}$ and noisy action tokens through self-attention, decoding the hidden states at the action-token positions into the predicted action chunk.

\paragraph{Learning objective.}
We use clean-action ($x_0$) prediction~\citep{flow_matching,ddpm} across all benchmarks. Let $\mathbf{C}_t$ denote the conditioning sequence constructed from observation $\mathbf{o}_t$. Given a clean action chunk $\mathbf{A}_t$, we sample a noise level $\tau\sim p(\tau)$ on $[0,1]$ and Gaussian noise $\boldsymbol{\epsilon}\sim\mathcal{N}(\mathbf{0},\mathbf{I})$, and construct the interpolated action $\mathbf{A}^{\tau}_t=(1-\tau)\mathbf{A}_t+\tau\boldsymbol{\epsilon}$. Conditioned on $\mathbf{C}_t$, the action expert $f_\theta$ predicts the clean action chunk from $\mathbf{A}^{\tau}_t$ and is optimized by
\begin{equation}
    \mathcal{L}(\theta)
    = \mathbb{E}_{\substack{
        (\mathbf{o}_t,\mathbf{A}_t)\sim\mathcal{D}\\
        \tau\sim p(\tau)\\
        \boldsymbol{\epsilon}\sim\mathcal{N}(\mathbf{0},\mathbf{I})
    }}
    \Bigl[
        \bigl\|
            f_\theta(\mathbf{A}_t^\tau,\tau\mid\mathbf{C}_t)
            -\mathbf{A}_t
        \bigr\|_2^2
    \Bigr].
    \label{eq:action-loss}
\end{equation}

All modules except the frozen SAM3 and DA3 encoders are optimized jointly under this objective. The noise-level distribution and more details are specified in Appendix~\ref{app:training-optimization}.

\section{Experiments}

We evaluate manipulation and generalization in simulation and the real world, then analyze MGQT through ablations and paired attention maps. Detailed attention analysis and inference benchmarking appear in Appendices~\ref{app:ablation-visualization-details} and~\ref{app:training-optimization}.

\subsection{Experimental Setup}
\label{sec:experimental-setup}

\paragraph{Benchmarks.}
We evaluate TARGET-VLA on SIMPLER WidowX~\citep{simpler}, CALVIN~\citep{calvin} (D$\rightarrow$D and ABC$\rightarrow$D), LIBERO~\citep{libero}, and RoboDojo~\citep{robodojo}, and assess zero-shot transfer from LIBERO to LIBERO-Plus~\citep{libero_plus}. Real-world evaluation on an AgileX dual-arm platform covers in-domain manipulation, shifted object positions, and object categories absent from the robot demonstrations. Benchmark descriptions and real-world evaluation protocols are provided in Appendices~\ref{app:simulation-protocols} and~\ref{app:real-world-protocols}, respectively.

\paragraph{Metrics.}
We report success rate (\%) for SIMPLER, LIBERO, LIBERO-Plus, and real-world tasks. Our LIBERO-Plus averages are weighted by evaluation counts, while external averages are quoted as reported in their respective sources. Real-world in-domain averages weight the three tasks equally. For RoboDojo, we average task-progress score (Score) and success rate (SR) equally across Generalization, Precision, Long-Horizon, and Memory, following the leaderboard's Avg.\ (w/o Open) metric. For CALVIN, we evaluate 1,000 five-subtask chains and report the mean number of consecutive subtasks completed before the first failure (Avg. Len., 0--5).
Success@$k$ is the percentage of chains completing the first $k$ subtasks. S@5 denotes Success@5.

\paragraph{Compared methods and reproduction.}
Baseline denotes the VLM backbone and action expert, conditioned on VLM representations and robot-state tokens. The w/o Guidance variant retains both frozen visual sources and query retrieval, but disables mask-derived attention biases and DA3 validity gating and embeddings. External results in Tables~\ref{tab:main-results} and~\ref{tab:perception-libero-plus} are taken from the original papers, benchmark studies, or the \href{https://robodojo-benchmark.com/leaderboard\#robodojo}{official RoboDojo leaderboard}. We reproduce X-VLA and $\pi_{0.5}$ on CALVIN D$\rightarrow$D using their officially recommended training settings and the same training dataset and evaluation scripts as TARGET-VLA. These entries are marked with $\dagger$.

\paragraph{Implementation details.}
We initialize the vision-language backbone from Florence-2-large~\citep{florence} and train a DiT action expert from scratch on the corresponding task-training data, without initialization from a robot-action-pretrained policy. SAM3 and DA3-Base remain frozen, while all remaining parameters are optimized jointly under the action objective. The default configuration uses 64 SAM3 and 40 DA3 condition tokens, in addition to the VLM and robot-state tokens. The full model contains approximately 1.83B parameters, of which 0.89B are trainable. We use AdamW with a default global batch size of 256 and perform inference with 10 denoising steps. Task-object prompts are extracted offline using spaCy-based noun-phrase extraction and deterministic dependency rules. For each instruction, the extracted prompts are fixed across evaluation episodes and shared by all variants that use SAM3 masks. See Appendix~\ref{app:implementation-evaluation} for more details.

\subsection{Evaluation on Simulation Benchmarks}
\label{sec:simulation-evaluation}

\begin{table*}[t]
\centering
\caption{Comparison with representative VLA policies across simulation benchmarks. Metrics are success rates (\%) except CALVIN (average task-chain length) and RoboDojo Score (task progress). LIBERO-Plus abbreviations denote camera viewpoints (Cam.), robot initial states (Robot), language (Lang.), lighting (Light), backgrounds (Backgr.), image noise (Noise), and object layouts (Layout). Our LIBERO-Plus average is count-weighted. Robot PT denotes robot-action pretraining beyond the target training set. The RoboDojo columns report Avg.\ (w/o Open) for every policy. TARGET-VLA uses visual memory. External values follow their reported protocols, and $\dagger$ marks our reproductions. Bold marks comparable column maxima.}
\label{tab:main-results}
\footnotesize
\setlength{\tabcolsep}{1.5pt}
\renewcommand{\arraystretch}{1.08}
\sisetup{mode=text,detect-weight=true,table-align-text-before=false,table-align-text-after=false}
\begin{tabular*}{\linewidth}{@{\extracolsep{\fill}}lc
  S[table-format=2.1]
  S[table-format=2.1]
  *{7}{S[table-format=3.1]}
  S[table-format=2.1]
  S[table-format=1.2]
  S[table-format=1.2,table-space-text-post={$^{\dagger}$}]
  S[table-format=2.2]
  S[table-format=2.2]@{}}
\toprule
\multirow{2}{*}{\bfseries Method} & \bfseries Robot & {\bfseries LIBERO} & {\bfseries SIMPLER} & \multicolumn{8}{c}{\bfseries LIBERO-Plus (Zero-shot)} & \multicolumn{2}{c}{\bfseries CALVIN} & \multicolumn{2}{c}{\bfseries RoboDojo} \\
\cmidrule(lr){3-3}\cmidrule(lr){4-4}\cmidrule(lr){5-12}\cmidrule(lr){13-14}\cmidrule(lr){15-16}
& \bfseries PT & {Avg.} & {WidowX} & {Cam.} & {Robot} & {Lang.} & {Light} & {Backgr.} & {Noise} & {Layout} & {Avg.} & {ABC$\rightarrow$D} & {D$\rightarrow$D} & {Score} & {SR (\%)} \\
\midrule
OpenVLA & \cmark & 76.5 & 8.3 & 0.8 & 3.5 & 23.0 & 8.1 & 34.8 & 15.2 & 28.5 & 15.6 & {-} & 1.41 & {-} & {-} \\
UniVLA (Bu et al.) & \cmark & 95.2 & {-} & 1.8 & 46.2 & 69.6 & 69.0 & 81.0 & 21.2 & 31.9 & 42.9 & 3.80 & {-} & {-} & {-} \\
$\pi_0$-FAST & \cmark & 85.5 & 39.5 & 65.1 & 21.6 & 61.0 & 73.2 & 73.2 & 74.4 & 68.8 & 61.6 & {-} & {-} & {-} & {-} \\
Discrete Diffusion VLA & \cmark & 96.3 & 54.2 & {-} & {-} & {-} & {-} & {-} & {-} & {-} & {-} & {-} & {-} & {-} & {-} \\
HiMoE-VLA & \cmark & 98.0 & {-} & {-} & {-} & {-} & {-} & {-} & {-} & {-} & {-} & {-} & 3.98 & {-} & {-} \\
GR00T-N1.6 & \cmark & 97.2 & 63.2 & {-} & {-} & {-} & {-} & {-} & {-} & {-} & {-} & 4.24 & {-} & {-} & {-} \\
ABot-M0 & \cmark & 98.6 & {-} & 60.4 & 67.9 & 86.4 & 96.2 & 91.6 & 86.4 & 82.6 & 80.5 & {-} & {-} & 4.41 & 1.99 \\
OpenVLA-OFT & \cmark & 97.1 & 31.3 & 56.4 & 31.9 & 79.5 & 88.7 & 93.3 & 75.8 & 74.2 & 69.6 & {-} & {-} & 0.24 & 0.00 \\
$\pi_0$ & \cmark & 94.4 & 27.8 & 13.8 & 6.0 & 58.8 & 85.0 & 81.4 & 79.0 & 68.9 & 53.6 & 3.92 & 3.76 & 4.29 & 1.85 \\
FLOWER & \cmark & 95.7 & 40.0 & {-} & {-} & {-} & {-} & {-} & {-} & {-} & {-} & 4.53 & 4.35 & {-} & {-} \\
UniVLA (Wang et al.) & \cmark & 95.5 & 69.8 & {-} & {-} & {-} & {-} & {-} & {-} & {-} & {-} & 4.41 & {-} & {-} & {-} \\
Being-H0.5 & \cmark & 98.9 & {-} & {-} & {-} & {-} & {-} & {-} & {-} & {-} & 78.5 & 4.48 & {-} & {-} & {-} \\
StarVLA-$\alpha$ & \xmark & 98.8 & 64.6 & 52.5 & 64.3 & 86.2 & 97.8 & 98.1 & 80.2 & 79.1 & 79.7 & {-} & {-} & 7.83 & 3.90 \\
Xiaomi-Robotics-0 & \cmark & 98.7 & 79.2 & {-} & {-} & {-} & {-} & {-} & {-} & {-} & {-} & \bfseries 4.75 & {-} & 8.61 & 5.18 \\
X-VLA & \cmark & 98.1 & 95.8 & {-} & {-} & {-} & {-} & {-} & {-} & {-} & {-} & 4.43 & 4.21$^{\dagger}$ & 12.52 & 8.02 \\
$\pi_{0.5}$ & \cmark & 97.6 & 46.9 & 75.8 & \bfseries 79.4 & 83.3 & 95.5 & 95.0 & 89.6 & 87.0 & 85.7 & 4.13 & 4.23$^{\dagger}$ & 13.80 & 8.25 \\
\midrule
\textbf{TARGET-VLA} & \xmark & \bfseries 99.1 & \bfseries 99.0 & \bfseries 89.7 & 64.8 & \bfseries 89.7 & \bfseries 99.5 & \bfseries 99.2 & \bfseries 96.4 & \bfseries 87.9 & \bfseries 88.8 & 4.68 & \bfseries 4.36 & \bfseries 28.16 & \bfseries 20.96 \\
\bottomrule
\end{tabular*}
\end{table*}

\paragraph{Manipulation performance across benchmarks.}
Table~\ref{tab:main-results} compares TARGET-VLA with representative VLA policies~\citep{openvla,pi0fast,discrete_diffusion_vla,himoe,gr00tn1_2025,abotm0,openvla_oft,pi0,flower,being_h05,starvla,xiaomi_robotics_0,xvla,pi05,univla_bu,univla_wang}. Without robot-action pretraining, TARGET-VLA reaches 99.1\% success on LIBERO, 99.0\% on SIMPLER WidowX, and 88.8\% in zero-shot transfer to LIBERO-Plus. Its average task-chain length is 4.36 on CALVIN D$\rightarrow$D and 4.68 on ABC$\rightarrow$D.

On RoboDojo, the visual-memory policy evaluated with the 145k exponential moving average (EMA) checkpoint achieves a success rate of 20.96\% and a task-progress score of 28.16 under Avg.\ (w/o Open). Appendix~\ref{app:detailed-results} reports the capability breakdown.

\begin{table}[t]
\centering
\caption{Zero-shot LIBERO-Plus success rates (\%) for perception-enhanced VLA methods. Our Avg. is count-weighted, while external Avg. is quoted as reported; w/o Guidance disables attention bias and DA3 validity conditioning. Cam., Lang., and Backgr. denote Camera, Language, and Background, respectively.}
\label{tab:perception-libero-plus}
\footnotesize
\setlength{\tabcolsep}{1.5pt}
    \begin{tabular*}{\linewidth}{@{\extracolsep{\fill}}lcccccccc@{}}
        \toprule
        Method & Cam. & Robot & Lang. & Light & Backgr. & Noise & Layout & \textbf{Avg.} \\
        \midrule
        Evo-Depth & 47.2 & 49.2 & 78.9 & 88.1 & 76.4 & 77.6 & 69.6 & 69.6 \\
        3DThinkVLA & 73.8 & 64.5 & 78.0 & 98.4 & 94.8 & 84.7 & 81.5 & 81.0 \\
        V-Link & 42.8 & 59.1 & 82.8 & 95.7 & 94.9 & 87.8 & 74.4 & 75.0 \\
        GuidedVLA & 73.7 & 51.4 & 62.6 & 94.6 & 89.0 & 85.2 & 79.9 & 75.4 \\
        Spatial Forcing & 20.1 & 13.4 & 40.9 & 29.1 & 33.4 & 25.7 & 39.3 & 29.1 \\
        \midrule
        w/o Guidance & 74.3 & 61.4 & 84.1 & 95.5 & 94.6 & 90.7 & 79.8 & 81.9 \\
        \textbf{TARGET-VLA} & \textbf{89.7} & \textbf{64.8} & \textbf{89.7} & \textbf{99.5} & \textbf{99.2} & \textbf{96.4} & \textbf{87.9} & \textbf{88.8} \\
        \bottomrule
    \end{tabular*}
\end{table}
\vspace{-6pt}

\paragraph{Zero-shot robustness on LIBERO-Plus.}
We next evaluate the generalization and robustness of TARGET-VLA by comparing it with perception-enhanced VLA methods on LIBERO-Plus~\citep{evo_depth,3dthinkvla,vlink,guidedvla,spatial_forcing}. Policies trained on LIBERO are evaluated under out-of-distribution perturbations in LIBERO-Plus without additional training. As shown in Table~\ref{tab:perception-libero-plus}, TARGET-VLA achieves the highest overall success rate among the compared perception-enhanced methods, reaching 88.8\% and exceeding the strongest baseline, 3DThinkVLA, by 7.8 percentage points. To further assess the contribution of the full guidance design, we compare TARGET-VLA with w/o Guidance using the same frozen visual sources and 104 auxiliary tokens. TARGET-VLA improves success across all seven perturbation categories, with the largest gains under camera-view changes (+15.4 percentage points) and object-layout changes (+8.1 points). These comparisons support the effectiveness of the guidance design under the evaluated distribution shifts. Robot-initial-state perturbations remain challenging, with a success rate of 64.8\%.

\subsection{Real-World Evaluation}
\label{sec:real-world-evaluation}

\begin{table*}[t]
\centering
\caption{CALVIN ABC$\rightarrow$D ablations. S@$k$ denotes first-$k$ subtask completion (\%). Avg.\ Len.\ is mean task-chain length (0--5). In (a), SAM3/DA3 denote condition-token branches. Baseline + DA3 still uses SAM3 masks. In (b), Aggregation denotes how visual features are aggregated into auxiliary condition tokens. Both query-based interfaces use 104 auxiliary tokens and retain the same validity conditioning, while Pooling uses 164 tokens. Panel (c) uses 104 tokens without mask concatenation. Validity denotes DA3 entity-token gating and validity embeddings. Full denotes TARGET-VLA.}
\label{tab:calvin-ablation}
\label{tab:visual-feature-integration}

\begingroup
\small
\setlength{\tabcolsep}{3pt}
\renewcommand{\arraystretch}{1.12}

\noindent
\makebox[\linewidth][l]{%
    \textbf{(a) Auxiliary visual sources}%
}
\par\vspace{3pt}

\begin{tabular*}{\linewidth}
{@{\extracolsep{\fill}}lcccccccc@{}}
\toprule
\multirow{2}{*}{Variant}
& \multirow{2}{*}{SAM3}
& \multirow{2}{*}{DA3}
& \multicolumn{5}{c}{Success@$k$ (\%) $\uparrow$}
& \multirow{2}{*}{Avg.\ Len.\ $\uparrow$} \\
\cmidrule(lr){4-8}
& & & 1 & 2 & 3 & 4 & 5 & \\
\midrule
Baseline
& \xmark & \xmark
& 97.1 & 93.4 & 86.9 & 79.5 & 72.1 & 4.29 \\

Baseline + SAM3
& \cmark & \xmark
& 98.4 & 94.9 & 89.8 & 84.6 & 77.4 & 4.45 \\

Baseline + DA3
& \xmark & \cmark
& 98.0 & 94.6 & 89.0 & 83.5 & 76.7 & 4.42 \\

\textbf{Full}
& \cmark & \cmark
& \textbf{99.5} & \textbf{96.4} & \textbf{94.7}
& \textbf{92.7} & \textbf{84.3} & \textbf{4.68} \\
\bottomrule
\end{tabular*}

\par\vspace{8pt}

\noindent
\begin{minipage}[t]{\columnwidth}
\textbf{(b) Visual feature integration}
\par\vspace{3pt}

\setlength{\tabcolsep}{2pt}
\begin{tabular*}{\linewidth}
{@{\extracolsep{\fill}}lccc@{}}
\toprule
Variant & Aggregation
& S@5 $\uparrow$ & Avg.\ Len.\ $\uparrow$ \\
\midrule
Pooling + mask input
& Pooling & 75.0 & 4.40 \\

Query retrieval + mask input
& Query & 77.0 & 4.45 \\

\textbf{Full (MGQT)}
& Query & \textbf{84.3} & \textbf{4.68} \\
\bottomrule
\end{tabular*}
\end{minipage}
\hfill
\begin{minipage}[t]{\columnwidth}
\textbf{(c) Internal MGQT components}
\par\vspace{3pt}

\setlength{\tabcolsep}{2pt}
\begin{tabular*}{\linewidth}
{@{\extracolsep{\fill}}lcccc@{}}
\toprule
Variant & Bias & Validity
& S@5 $\uparrow$ & Avg.\ Len.\ $\uparrow$ \\
\midrule
w/o Guidance
& \xmark & \xmark & 74.3 & 4.35 \\

w/o Attention Bias
& \xmark & \cmark & 77.0 & 4.48 \\

w/o Validity
& \cmark & \xmark & 82.1 & 4.55 \\

\textbf{Full}
& \cmark & \cmark
& \textbf{84.3} & \textbf{4.68} \\
\bottomrule
\end{tabular*}
\end{minipage}

\endgroup
\end{table*}

\begin{figure}[tb]
    \centering
    \includegraphics[width=\linewidth]{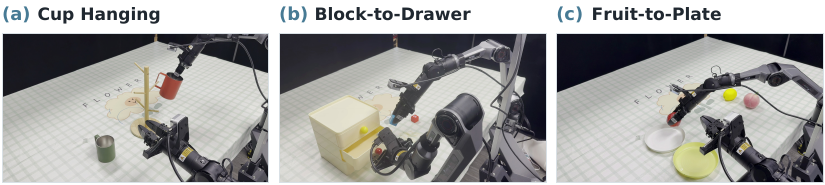}
    \caption{Real-world tasks on AgileX. Execution sequences for in-domain and generalization settings are provided in Appendix~\ref{app:real-world-execution-sequences}.}
    \label{fig:real-world-tasks}
\end{figure}

\paragraph{Platform and tasks.}
To validate TARGET-VLA in physical manipulation, we evaluate it on three AgileX dual-arm tasks: Cup Hanging, Block-to-Drawer, and Fruit-to-Plate (Figure~\ref{fig:real-world-tasks}). We compare against $\pi_{0.5}$ and include Baseline and w/o Guidance as internal ablations. All methods use the same 613 task-specific demonstrations for training or fine-tuning and matched evaluation instructions and initial layouts. Detailed protocols are provided in Appendix~\ref{app:real-world-protocols}.

\begin{figure}[t]
    \centering
    \includegraphics[width=\linewidth]{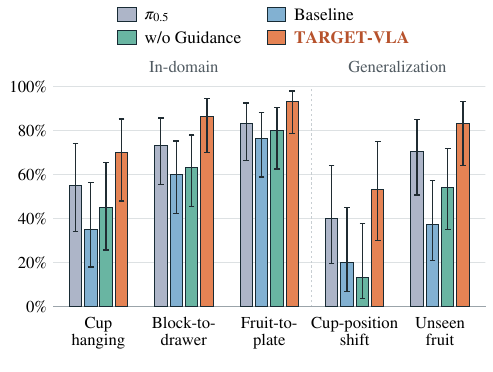}
    \caption{Real-world performance on AgileX. Bars show success rates with Wilson 95\% confidence intervals: 20/30/30 trials for the three in-domain tasks and 15/24 for position shifts/unseen fruits.}
    \label{fig:real-world-ablation}
\end{figure}

\paragraph{In-domain manipulation performance.} We first evaluate performance on the three in-domain tasks using demonstrated object categories. As shown in Figure~\ref{fig:real-world-ablation}, TARGET-VLA achieves the highest observed success rate on each task. Its task-averaged success reaches 83.3\%, compared with 70.6\% for $\pi_{0.5}$ and 62.8\% for w/o Guidance. These observed gains support the effectiveness of TARGET-VLA on the three evaluated physical manipulation tasks.

\paragraph{Generalization to shifted positions and unseen objects.} To assess generalization beyond the demonstration conditions, we evaluate the trained policies under position and object changes without further training. Cup Hanging uses cup-position shifts of up to 10\,cm with the rack fixed, while Fruit-to-Plate uses avocado and mango, which are absent from the robot demonstrations. TARGET-VLA achieves success rates of 53.3\% and 83.3\%, respectively, outperforming both $\pi_{0.5}$ and w/o Guidance (Figure~\ref{fig:real-world-ablation}). Relative to w/o Guidance, the gains in task success rates are 40.0 and 29.2 percentage points, respectively. These results support the contribution of the complete guidance design to generalization under the evaluated position and object variations.

\subsection{Ablation Studies}
\label{sec:ablation-studies}

Our ablation study examines three aspects of MGQT: (a) the contribution of auxiliary visual sources, (b) interfaces for integrating dense visual features into the action expert, and (c) the roles of attention bias and validity conditioning (Table~\ref{tab:calvin-ablation}). All evaluated variants retain the same VLM backbone and are trained with the same data and optimization schedule, then evaluated on the same 1,000 CALVIN ABC$\rightarrow$D task chains. The comparisons in panels (b,c) retain both frozen visual sources. Paired-bootstrap confidence intervals quantify uncertainty over evaluation chains for the trained models (Appendix~\ref{app:ablation-protocols}).

\paragraph{Auxiliary visual sources.}
We first compare Baseline with variants incorporating either or both auxiliary visual branches to examine the individual and combined contributions of SAM3 and DA3 features to overall task performance (Table~\ref{tab:calvin-ablation}(a)). Adding either branch improves performance over Baseline, while combining both achieves the strongest results, increasing average task-chain length by 0.23 and Success@5 by 6.9 percentage points over the better single-branch configuration. These results support jointly using SAM3 and DA3 features within MGQT to complement VLM representations.

\paragraph{Visual feature integration.}
We next examine how the visual feature integration interface affects action prediction by comparing MGQT with pooling- and query-based alternatives that receive masks as feature inputs (Table~\ref{tab:calvin-ablation}(b)). All three interfaces use the same frozen visual sources, while the two query-based variants also use 104 auxiliary tokens and retain the same validity conditioning. Full outperforms both alternatives, improving average task-chain length by 0.23 and Success@5 by 7.3 percentage points over Query retrieval + mask input. These results support MGQT's combination of query-based feature aggregation and spatial guidance as an effective interface for integrating dense visual representations into action prediction.

\paragraph{Internal MGQT components.}
Finally, we examine the roles of attention bias and validity conditioning by removing them individually and jointly, while retaining the same visual sources and query architecture for a controlled comparison (Table~\ref{tab:calvin-ablation}(c)). Removing attention bias or validity conditioning from Full reduces average task-chain length by 0.20 and 0.13, respectively, and removing both further degrades performance. The performance drops under both individual ablations indicate that each component contributes to MGQT's effectiveness, supporting the use of spatial guidance during retrieval together with detection-status conditioning for action prediction.

\subsection{Retrieval Analysis}
\label{sec:retrieval-analysis}

\begin{figure}[t]
\centering
\includegraphics[width=\linewidth]
{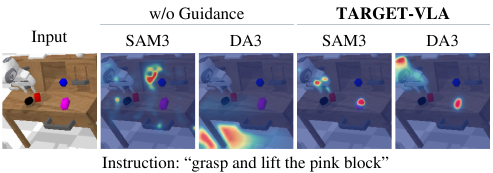}
\caption{Paired query-to-feature attention on the same
observation. Maps are independently normalized for display.
DA3 combines the end-effector and object retrieval streams.}
\label{fig:retrieval-tam}
\vspace{-6pt}
\end{figure}

Following the ablations, we examine how mask guidance changes the spatial distribution of query-to-feature attention. We compare Full and w/o Guidance on 500 matched CALVIN ABC$\rightarrow$D observations to assess their attention to task-relevant scene regions. As illustrated in Figure~\ref{fig:retrieval-tam}, Full concentrates attention around the prompted pink block and end effector, whereas unguided retrieval also exhibits prominent responses in background regions.

We quantify this behavior using target attention mass (TAM), which measures attention weighted by the same soft masks used for retrieval guidance. Relative to w/o Guidance, Full increases TAM by 48.6 percentage points for SAM3 and by 66.4 and 69.0 points for DA3 end-effector and object retrieval, respectively. These results show that MGQT redirects query attention toward the mask-defined regions, complementing the task-performance evidence from the preceding ablations. Definitions, evaluation protocols, confidence intervals, and additional visualizations are provided in Appendix~\ref{app:ablation-visualization-details}.

\section{Conclusion}
\label{sec:conclusion}
We introduced TARGET-VLA, a framework that integrates visual foundation models into action learning through task-guided retrieval.
Its MGQT interface combines spatial guidance with feature aggregation learned from robot demonstrations, adapting the use of pretrained representations while keeping their encoders frozen.
Simulation and real-world experiments show improved manipulation performance across the tested tasks and transfer settings.
Ablations of the visual conditioning interface further show that MGQT outperforms unguided retrieval and interfaces that concatenate masks with features.

\textbf{Limitations and Future Work.} TARGET-VLA uses additional vision foundation models at inference, increasing latency and memory use relative to Baseline. Our results show that rich visual features and task-relevant visual information can improve robotic manipulation. Future work will explore stronger visual representations that are more closely coupled with manipulation tasks. We also aim to distill this visual knowledge into the policy, with the goal of retaining these benefits without additional inference overhead.

\section*{LLM Usage Statement}
We used OpenAI Codex to assist with editing and refining author-prepared manuscript text, related work and citations, code, figures, and data-related materials. The authors reviewed the AI-assisted material incorporated into this work and take full responsibility for all submitted content.

{
    \small
    \bibliography{main}
}

\clearpage
\appendix
\section*{Appendix}
\AddToHook{env/table/begin}{\small\renewcommand{\arraystretch}{1.1}}
\AddToHook{env/table*/begin}{\small\renewcommand{\arraystretch}{1.1}}
\section{Detailed Simulation Results}
\label{app:detailed-results}
\label{app:simulation-protocols}

The following tables report per-task, per-suite, or per-capability results for TARGET-VLA.

\paragraph{SIMPLER WidowX.}
We evaluate four tasks: putting a spoon on a towel, putting a carrot on a plate, stacking a green block on a yellow block, and putting an eggplant in a yellow basket.

\begin{table}[H]
\centering
\caption{Success rates (\%) on the four SIMPLER WidowX tasks.}
\label{tab:simpler-detail}
\small
\setlength{\tabcolsep}{3pt}
\begin{tabular}{lccccc}
\toprule
Method & \shortstack{Put\\Spoon} & \shortstack{Put\\Carrot} & \shortstack{Stack\\Block} & \shortstack{Put\\Eggplant} & Avg. \\
\midrule
TARGET-VLA & 100.0 & 95.8 & 100.0 & 100.0 & \textbf{99.0} \\
\bottomrule
\end{tabular}
\end{table}

\paragraph{CALVIN.}
D$\rightarrow$D uses environment D for both training and evaluation, whereas ABC$\rightarrow$D trains on environments A, B, and C and evaluates on the unseen environment D.

\begin{table}[H]
\centering
\caption{Task-chain performance on CALVIN D$\rightarrow$D. Success@$k$ denotes the percentage of sequences completing the first $k$ subtasks. Avg. Len. is the average task-chain length (0--5).}
\label{tab:calvin-d-detail}
\small
\setlength{\tabcolsep}{3pt}
\begin{tabular}{lcccccc}
\toprule
\multirow{2}{*}{Method} & \multicolumn{5}{c}{Success@$k$ (\%) $\uparrow$} & \multirow{2}{*}{Avg. Len. $\uparrow$} \\
\cmidrule(lr){2-6}
& 1 & 2 & 3 & 4 & 5 & \\
\midrule
TARGET-VLA & 96.5 & 92.3 & 87.4 & 82.5 & 77.0 & \textbf{4.36} \\
\bottomrule
\end{tabular}
\end{table}

\begin{table}[H]
\centering
\caption{Task-chain performance on CALVIN ABC$\rightarrow$D, using the metrics in Table~\ref{tab:calvin-d-detail}.}
\label{tab:calvin-abc-detail}
\small
\setlength{\tabcolsep}{3pt}
\begin{tabular}{lcccccc}
\toprule
\multirow{2}{*}{Method} & \multicolumn{5}{c}{Success@$k$ (\%) $\uparrow$} & \multirow{2}{*}{Avg. Len. $\uparrow$} \\
\cmidrule(lr){2-6}
& 1 & 2 & 3 & 4 & 5 & \\
\midrule
TARGET-VLA & 99.5 & 96.4 & 94.7 & 92.7 & 84.3 & \textbf{4.68} \\
\bottomrule
\end{tabular}
\end{table}

\paragraph{LIBERO and LIBERO-Plus.}
The four LIBERO suites evaluate spatial relations, object variation, different task goals, and long-horizon manipulation. We evaluate the LIBERO-trained policy zero-shot on LIBERO-Plus using its official settings. LIBERO-Plus evaluates perturbations to camera viewpoints, robot initial states, language instructions, lighting, backgrounds, image noise, and object layouts. Category-level results are reported in Table~\ref{tab:perception-libero-plus}, with our overall success rate weighted by evaluation counts.

\begin{table}[H]
\centering
\caption{Success rates (\%) across the four LIBERO suites.}
\label{tab:libero-detail}
\small
\setlength{\tabcolsep}{5pt}
\begin{tabular}{lccccc}
\toprule
Method & Spatial & Object & Goal & Long & Avg. \\
\midrule
TARGET-VLA & 99.0 & 100.0 & 99.6 & 97.8 & \textbf{99.1} \\
\bottomrule
\end{tabular}
\end{table}

\paragraph{RoboDojo.}
The w/o Open evaluation covers 46 task configurations and 1,700 layouts. Open adds eight tasks and 400 layouts, with three successes. Table~\ref{tab:robodojo-detail} reports both averages.

At training and inference, visual memory adds the initial head-camera frame and four past frames at offsets of 25, 50, 100, and 200 control steps. Each past frame contributes a $4{\times}4$ grid of pooled tokens with sinusoidal relative-time embeddings. Unavailable slots are masked. Florence fuses visual memory with the three current views and the instruction.

\begin{table*}[t]
\centering
\caption{RoboDojo results by capability for the 145k EMA checkpoint with visual memory. Avg.\ (w/o Open) averages the first four capabilities, as in Table~\ref{tab:main-results}. Avg.\ (all) averages all five.}
\label{tab:robodojo-detail}
\small
\setlength{\tabcolsep}{3pt}
\begin{tabular*}{\linewidth}{@{\extracolsep{\fill}}llccccccc@{}}
\toprule
Method & Metric & Generalization & Precision & Long-Horizon & Memory & Open & \shortstack{Avg.\\(w/o Open)} & \shortstack{Avg.\\(all)} \\
\midrule
\multirow{2}{*}{TARGET-VLA} & Score & 19.00 & 24.19 & 29.35 & 40.12 & 0.94 & \textbf{28.16} & 22.72 \\
& SR (\%) & 14.17 & 15.75 & 14.25 & 39.67 & 0.75 & \textbf{20.96} & 16.92 \\
\bottomrule
\end{tabular*}
\end{table*}

\section{Additional Ablation Studies}
\label{app:feature-integration-studies}

\begin{table*}[t]
\centering
\caption{Additional ablations and exploratory variants on CALVIN ABC$\rightarrow$D. Success@$k$ denotes completion of the first $k$ subtasks (\%). Avg. Len. is the mean task-chain length (0--5). Indented rows add an extension to the preceding variant. Reference rows repeat the corresponding results from Table~\ref{tab:calvin-ablation}.}
\label{tab:feature-integration-studies}
\small
\setlength{\tabcolsep}{4pt}
\renewcommand{\arraystretch}{1.1}
\begin{tabular*}{\linewidth}{@{\extracolsep{\fill}}lcccccc@{}}
\toprule
\multirow{2}{*}{Variant} & \multicolumn{5}{c}{Success@$k$ (\%) $\uparrow$} & \multirow{2}{*}{Avg. Len. $\uparrow$} \\
\cmidrule(lr){2-6}
& 1 & 2 & 3 & 4 & 5 & \\
\midrule
Baseline & 97.1 & 93.4 & 86.9 & 79.5 & 72.1 & 4.29 \\
\midrule
\multicolumn{7}{@{}l}{\textit{Single-source guidance comparisons}} \\
Baseline + SAM3, w/o Guidance & 98.5 & 94.4 & 88.8 & 82.0 & 75.0 & 4.39 \\
Baseline + SAM3 & 98.4 & 94.9 & 89.8 & 84.6 & 77.4 & 4.45 \\
Baseline + DA3, w/o Guidance & 98.3 & 94.2 & 86.7 & 80.8 & 73.7 & 4.34 \\
Baseline + DA3 & 98.0 & 94.6 & 89.0 & 83.5 & 76.7 & 4.42 \\
\midrule
\multicolumn{7}{@{}l}{\textit{Exploratory feature integration (SAM3 + DA3)}} \\
Pooling & \textbf{99.8} & 96.2 & 89.8 & 82.9 & 74.7 & 4.43 \\
\quad + auxiliary prediction & 99.4 & 95.9 & 89.7 & 83.0 & 74.9 & 4.43 \\
w/o Guidance & 98.0 & 93.4 & 88.0 & 80.9 & 74.3 & 4.35 \\
\quad + sink tokens & 98.6 & 94.9 & 90.0 & 84.4 & 77.1 & 4.45 \\
\midrule
\multicolumn{7}{@{}l}{\textit{Mask guidance representation}} \\
Binary-mask guidance & 99.2 & \textbf{96.7} & 92.9 & 87.8 & 81.1 & 4.58 \\
\textbf{TARGET-VLA (soft masks)} & 99.5 & 96.4 & \textbf{94.7} & \textbf{92.7} & \textbf{84.3} & \textbf{4.68} \\
\bottomrule
\end{tabular*}
\end{table*}

Table~\ref{tab:feature-integration-studies} reports additional CALVIN ABC$\rightarrow$D ablations. All variants share the VLM backbone, data, optimization schedule, and frozen encoder for each retained branch. We evaluate final 100k checkpoints following Appendix~\ref{app:ablation-protocols}.

\paragraph{Single-source guidance comparisons.}
We compare guided and unguided SAM3 and DA3 retrieval with 64 and 40 condition tokens, respectively. Guidance increases average task-chain length from 4.39 to 4.45 for SAM3 and from 4.34 to 4.42 for DA3. Success@5 rises from 75.0\% to 77.4\% and from 73.7\% to 76.7\%, respectively, showing gains in both metrics for each source. The SAM3 unguided variant removes its mask-dependent attention bias, while the DA3 unguided variant additionally removes entity-validity gating and validity embeddings. The guided DA3 variant still uses SAM3 masks but supplies no SAM3 condition tokens.

\paragraph{Pooling baseline.}
Pooling concatenates max-pooled and average-pooled features along channels, supplying 100 SAM3 and 64 DA3 tokens without mask inputs. Adding masks (Table~\ref{tab:calvin-ablation}) changes average task-chain length from 4.43 to 4.40 and Success@5 from 74.7\% to 75.0\%, with no consistent gain across these metrics in this configuration.

\paragraph{Auxiliary feature and depth prediction.}
For the Pooling variant, two convolutional heads read the hidden states at the SAM3 and DA3 token positions in the final action-expert block. The SAM3 head reshapes its 100 tokens into a $10\times10$ grid and reconstructs the corresponding frozen SAM3 FPN features on a $20\times20$ grid using a $1\times1$ projection, one stride-2 transposed convolution, and a $3\times3$ output convolution, with 256 hidden channels. The DA3 head reshapes its 64 tokens into an $8\times8$ grid and predicts a $32\times32$ log-depth map using a $1\times1$ projection, two stride-2 transposed convolutions with 128 and 64 output channels, and a $3\times3$ output convolution. Both heads use GroupNorm and GELU before the output convolution.

The SAM3 loss is the mean per-location cosine distance across feature channels. For DA3, the frozen log-depth target is bilinearly resized to the prediction grid. Prediction and target are each centered by their spatial mean and divided by their spatial standard deviation plus $10^{-4}$, independently per sample, before computing mean squared error. The SAM3 and DA3 losses have weights 0.05 and 0.1 and are added to the action objective. Both targets are detached from the computation graph.

\paragraph{Additional sink tokens.} Softmax attention distributes unit mass across all feature positions, potentially assigning attention to irrelevant regions when no feature strongly matches a query. Inspired by attention sinks~\citep{attentionsink}, we append four learnable tokens to each projected SAM3 and DA3 feature sequence. The condition queries attend jointly to the spatial features and these non-spatial key--value tokens, providing an alternative destination for attention mass.

Auxiliary prediction leaves average task-chain length unchanged at the reported precision (4.43), with Success@5 of 74.9\% versus 74.7\% for Pooling. Sink tokens increase average task-chain length for unguided retrieval from 4.35 to 4.45 and Success@5 from 74.3\% to 77.1\%. Both metrics remain below TARGET-VLA (4.68 and 84.3\%).

\paragraph{Soft versus binary mask guidance.}
With all other settings unchanged, soft masks improve average task-chain length from 4.577 to 4.676 (paired-bootstrap 95\% CI for the gain: $[0.015,\,0.185]$). Success@5 rises from 81.1\% to 84.3\%, although its gain interval includes zero. The largest success-rate gain is at Success@4 (87.8\% to 92.7\%), while soft masks are slightly lower at Success@2 (96.4\% versus 96.7\%). Soft masks may benefit retrieval by preserving graded spatial weights that binarization discards, allowing finer modulation of query--feature attention.

\section{Implementation and Evaluation Details}
\label{app:implementation-evaluation}

Unless otherwise specified, the following model configuration and optimization settings are shared across benchmarks.

\subsection{Model Configuration}
\label{app:model-configuration}

\paragraph{Pretrained models and action expert.}
We initialize the vision-language backbone from \texttt{florence-community/Florence-2-large}, remove its language decoder, and use the encoder outputs as VLM tokens that condition the action expert. SAM3 and DA3 are initialized from \texttt{facebook/sam3} and \texttt{depth-anything/da3-base}, respectively, and remain frozen throughout training. The action expert uses a DiT architecture with 24 Transformer blocks, a hidden dimension of 1,024, and 16 attention heads. Noise-level embeddings are added to the projected conditioning tokens. All reported TARGET-VLA variants use clean-action ($x_0$) prediction across benchmarks, with 10 denoising steps at inference.

\paragraph{Visual feature extraction and spatial sources.}
SAM3 and DA3 process the main-view image at resolutions of $280\times280$ and $224\times224$, respectively. For SAM3, we use the penultimate FPN hidden state, \texttt{fpn\_hidden\_states[-2]}, retaining its spatial organization for query-based retrieval. This feature map is resized to $80\times80$ and passed through an MLP-based encoder to form the SAM3 source tokens. For DA3, we use \texttt{fused\_main}, the multi-scale representation produced by the frozen DualDPT feature-fusion stage immediately before the depth-prediction head, together with the log-depth decoded from this feature. The fused feature and log-depth are resized to $40\times40$ and passed through an MLP-based encoder to form the DA3 source tokens.

\paragraph{Query-transformer configuration.}
The SAM3 MGQT has one block and 64 learnable queries. DA3 uses two entity streams sharing one mask-guided block and 32 base queries, with separate end-effector and object type embeddings. A second block aggregates their 64 concatenated tokens using 40 queries without spatial bias. All blocks use $d_{\mathrm{ret}}=256$, eight heads, and a two-layer GELU feed-forward network with 1,024 hidden units. Query self-attention, cross-attention, and feed-forward sublayers use pre-layer normalization and residual connections. Two-layer output MLPs project the 64 SAM3 and 40 DA3 tokens to $d_{\mathrm{cond}}=1024$.

\paragraph{Prompt construction and detection validity.}
Task-object prompts are extracted offline using spaCy-based noun-phrase extraction followed by deterministic dependency rules, then cached before training and evaluation. For example, ``stack the grasped block'' yields the object prompt ``block''. The fixed end-effector prompt is ``robot end effector''. For each prompt, the SAM3 semantic segmentation logits are passed through a sigmoid to form a soft mask. A prompted entity is valid if its maximum detection logit is at least 0. The soft masks are not additionally zeroed by these validity indicators. The object mask is the pixelwise maximum of the valid task-object masks, and object validity indicates that at least one such prompt is detected. The SAM3 guidance mask is the pixelwise maximum of the end-effector and object masks. SAM3 tokens are not zeroed. In the DA3 branch, intermediate tokens for an undetected entity are set to zero before Query Aggregation. A learned linear projection of the two validity indicators $[v_{\mathrm{eef}},v_{\mathrm{obj}}]$ is added to the final DA3 condition tokens.

\paragraph{Mask-guidance parameters.}
SAM3 retrieval and DA3 entity retrieval each use a learned scalar guidance strength $\lambda$, initialized to 1. The DA3 scalar is shared between the end-effector and object streams. We use $\delta=10^{-6}$ in the logarithmic mask bias. For the final CALVIN ABC$\rightarrow$D checkpoint used in evaluation, the learned guidance strengths are $\lambda_{\mathrm{sam3}}=0.9595$ and $\lambda_{\mathrm{da}}=0.9932$.

\subsection{Training and Inference Settings}
\label{app:training-optimization}

\begin{table*}[t]
\centering
\begin{minipage}{0.75\textwidth}
\centering
\caption{Benchmark-specific training configurations. $H_{\mathrm{pred}}$ is the predicted action-chunk length and $H_{\mathrm{exec}}$ is the number of actions executed before replanning. RoboDojo uses the 145k EMA checkpoint from a 150k-step schedule. LIBERO-Plus uses the LIBERO-trained policy without additional training.}
\label{tab:benchmark-training-configs}
\small
\setlength{\tabcolsep}{3pt}
\renewcommand{\arraystretch}{1.1}
\begin{tabular*}{\linewidth}{@{\extracolsep{\fill}}lcccll@{}}
\toprule
Benchmark & Training Steps & $H_{\mathrm{pred}}$ & $H_{\mathrm{exec}}$ & Data Augmentation & Action Space \\
\midrule
SIMPLER WidowX & 100k & 10 & 10 & ColorJitter & EEF (6D rot.) \\
CALVIN D$\rightarrow$D & 100k & 10 & 10 & Crop + ColorJitter & EEF (6D rot.) \\
CALVIN ABC$\rightarrow$D & 100k & 10 & 10 & Crop + ColorJitter & EEF (6D rot.) \\
LIBERO & 100k & 16 & 16 & ColorJitter & EEF (6D rot.) \\
RoboDojo (visual memory) & 145k & 30 & 20 & ColorJitter & EEF (6D rot.) \\
AgileX real world & 50k & 30 & 30 & ColorJitter & Joint Angles \\
\bottomrule
\end{tabular*}
\end{minipage}
\end{table*}

\paragraph{Hardware and training budget.}
We use BF16 mixed precision and gradient checkpointing. The default setup uses eight 80\,GB NVIDIA A100 GPUs with a global batch size of 256 (32 per GPU). RoboDojo uses eight 80\,GB NVIDIA A800 GPUs with a global batch size of 64 (eight per GPU). Table~\ref{tab:benchmark-training-configs} lists the steps of the evaluated checkpoints. For each observation--action pair, we reuse visual conditioning across four independent noise-level and Gaussian-noise draws (16 for RoboDojo). Unless specified otherwise, we sample $z\sim\mathcal{N}(0,1)$ and set $\tau=0.001+0.999\,\sigma(z)$, where $\sigma$ is the sigmoid function.

\paragraph{Optimization and action representation.}
We use AdamW with $\beta_1=0.9$ and $\beta_2=0.999$ (0.95 for RoboDojo). The peak learning rates are $10^{-5}$ for Florence and $10^{-4}$ for the other trainable modules. Weight decay is 0.01 for eligible parameters outside Florence by default and in both groups for RoboDojo. During the first 1,000 steps, the default schedule holds Florence fixed and linearly warms up the other learning rate. RoboDojo warms up both learning rates. Both schedules then decay to 10\% of the peak rates by cosine annealing. We clip the gradient norm to 1.0 and compute action loss over valid dimensions. Simulation policies predict end-effector poses with 6D rotations (absolute poses in the head-camera frame for RoboDojo), and the AgileX policy predicts joint angles.

\paragraph{Action sampling.}
Starting from Gaussian action noise, we take 10 explicit Euler steps with $\tau_i=1-i/10$ for $i=0,\ldots,10$. With clean-action predictions $\widehat{\mathbf{A}}_{0,i}=f_\theta(\mathbf{A}_i,\tau_i\mid\mathbf{C})$, we update
\[
    \mathbf{A}_{i+1}
    =\mathbf{A}_i-(\tau_i-\tau_{i+1})
      \frac{\mathbf{A}_i-\widehat{\mathbf{A}}_{0,i}}{\tau_i}.
\]
The model receives $1000\tau_i$ and is evaluated only at $\tau_i>0$, avoiding division by zero.

\paragraph{Inference benchmarking.}
Table~\ref{tab:inference-cost} reports inference cost on an RTX 4090. Baseline, w/o Guidance, and TARGET-VLA use BF16, batch size 1, 10 denoising steps, and \texttt{torch.compile}. Latency covers the complete model forward pass, including visual encoding, mask generation where applicable, and action generation. We report the mean and standard deviation over 100 measurements after compilation and warm-up. Memory is peak allocated GPU memory. The three-view, 50-step action-chunk configuration is shared across the timing comparison, including the optimized JAX $\pi_{0.5}$ reference. This is a standardized timing setup, not the AgileX deployment configuration, whose horizon is 30 (Table~\ref{tab:benchmark-training-configs}).

The complete guidance configuration adds 4.6\,ms (5.7\%) over w/o Guidance and 29.3\,ms over Baseline. Both retrieval variants use 4.5\,GB peak allocated GPU memory, versus 2.4\,GB for Baseline.

\begin{table}[H]
\centering
\caption{Inference cost on an RTX 4090 with three observation views and 50-step action chunks. Latency is reported as mean $\pm$ standard deviation. The official optimized JAX implementation of $\pi_{0.5}$ is included as an implementation-specific reference rather than a controlled comparison of architectural efficiency.}
\label{tab:inference-cost}
\small
\setlength{\tabcolsep}{7pt}
\begin{tabular}{@{}lcc@{}}
\toprule
Variant & Latency (ms) & GPU Memory (GB) \\
\midrule
Baseline & $56.0 \pm 0.3$ & 2.4 \\
w/o Guidance & $80.7 \pm 0.5$ & 4.5 \\
TARGET-VLA & $85.3 \pm 0.6$ & 4.5 \\
\midrule
$\pi_{0.5}$ (reference) & $63.7 \pm 0.3$ & 8.5 \\
\bottomrule
\end{tabular}
\end{table}

\subsection{Real-World Data and Evaluation Protocols}
\label{app:real-world-protocols}

\begin{table*}[!t]
\centering
\caption{Real-world success rates (\%), with successful/total trials in parentheses.}
\label{tab:real-world-detail}
\small
\setlength{\tabcolsep}{5pt}
\begin{tabular*}{\linewidth}{@{\extracolsep{\fill}}llcccc@{}}
\toprule
Setting & Task & $\pi_{0.5}$ & Baseline & w/o Guidance & TARGET-VLA \\
\midrule
\multirow{3}{*}{In-domain}
& Cup Hanging & 55.0 (11/20) & 35.0 (7/20) & 45.0 (9/20) & \textbf{70.0 (14/20)} \\
& Block-to-Drawer & 73.3 (22/30) & 60.0 (18/30) & 63.3 (19/30) & \textbf{86.7 (26/30)} \\
& Fruit-to-Plate & 83.3 (25/30) & 76.7 (23/30) & 80.0 (24/30) & \textbf{93.3 (28/30)} \\
\midrule
\multirow{2}{*}{Generalization}
& Cup-position shift & 40.0 (6/15) & 20.0 (3/15) & 13.3 (2/15) & \textbf{53.3 (8/15)} \\
& Unseen fruit & 70.8 (17/24) & 37.5 (9/24) & 54.2 (13/24) & \textbf{83.3 (20/24)} \\
\bottomrule
\end{tabular*}
\end{table*}

\paragraph{Platform and demonstrations.}
The AgileX dual-arm platform uses one fixed camera and two wrist-mounted cameras. The demonstration dataset contains 121 Cup Hanging trajectories, 306 Block-to-Drawer trajectories, and 186 Fruit-to-Plate trajectories. These 613 demonstrations are pooled to train or fine-tune one multi-task policy per method. The drawer tasks cover six combinations of block and ball colors, while the fruit tasks cover strawberry, lemon, and peach with white and yellow plates.

\paragraph{In-domain evaluation and success criteria.}
Each method is evaluated on 20 Cup Hanging trials, 30 Block-to-Drawer trials, and 30 Fruit-to-Plate trials using demonstrated object categories and in-domain configurations. The latter two tasks each include five trials per instruction combination. Instructions and initial layouts are matched across methods.

Success requires releasing both cups onto rack hooks by their handles, placing the specified block inside the drawer containing the specified ball, or placing the specified fruit on the specified plate, respectively. Success is assessed after release, without human intervention.

\paragraph{Position changes.}
Both cups are jointly translated to positions within a 10\,cm neighborhood of their reference locations, while preserving their relative arrangement and keeping the rack fixed. We evaluate 15 layouts visible to the fixed camera and reachable by the robot. The same layouts are used for all methods.

\paragraph{Unseen fruits.}
Avocado and mango are absent from the robot demonstration dataset. Combining each fruit with the white and yellow plates yields four settings: avocado-to-white, avocado-to-yellow, mango-to-white, and mango-to-yellow. Each setting is evaluated six times, totaling 24 trials per method, with initial layouts matched across methods. Task-object prompts are extracted from the evaluation instructions using the same offline procedure as for training.

\paragraph{Method comparison and reporting.}
All methods use the same pooled demonstrations, matched evaluation layouts, and 50,000 training or fine-tuning steps. We initialize $\pi_{0.5}$ from its official released checkpoint. TARGET-VLA, Baseline, and w/o Guidance initialize Florence from pretrained weights without robot-action-pretrained policy weights. SAM3 and DA3 branches use their corresponding pretrained encoders.

\subsection{Ablation Protocols}
\label{app:ablation-protocols}

\paragraph{Controlled-ablation protocol.}
All variants in Tables~\ref{tab:calvin-ablation} and~\ref{tab:feature-integration-studies} share the training seed, CALVIN ABC$\rightarrow$D data, and optimization schedule (Appendix~\ref{app:training-optimization}). Final 100k checkpoints are evaluated on 1,000 matched task chains with identical environment seeds and sequence order. Paired comparisons jointly resample aligned chain outcomes 10,000 times (seed 0) for percentile 95\% intervals, measuring evaluation-chain uncertainty rather than training variability. Guided--unguided component pairs match visual sources and token budgets. Unguided variants remove attention biases and DA3 token gating and validity embeddings.

\paragraph{Paired-bootstrap results.}
Table~\ref{tab:ablation-paired-bootstrap} reports differences from unrounded per-chain outcomes. All four Avg.\ Len.\ intervals lie above zero. With query retrieval and validity conditioning retained, Full exceeds Query retrieval + mask input by 0.231 in Avg.\ Len.\ and 7.3 percentage points in Success@5, with both intervals above zero. For w/o Validity, the Success@5 gain interval includes zero, leaving the five-subtask completion gain uncertain.

\begin{table}[t]
\centering
\caption{Paired-bootstrap differences on 1,000 CALVIN ABC$\rightarrow$D task chains. $\Delta$ denotes Full minus the listed variant, with percentile 95\% confidence intervals. S@5 differences are in percentage points.}
\label{tab:ablation-paired-bootstrap}
\small
\setlength{\tabcolsep}{3pt}
\renewcommand{\arraystretch}{1.08}
\begin{tabular*}{\linewidth}{@{\extracolsep{\fill}}llcc@{}}
\toprule
Variant & Metric & $\Delta$ & 95\% CI \\
\midrule
\multirow{2}{*}{\shortstack[l]{Pooling +\\mask input}}
& Avg.\ Len. & $+0.272$ & $[0.184,\,0.365]$ \\
& S@5 & $+9.3$ & $[5.9,\,12.8]$ \\
\midrule
\multirow{2}{*}{\shortstack[l]{Query retrieval\\+ mask input}}
& Avg.\ Len. & $+0.231$ & $[0.139,\,0.325]$ \\
& S@5 & $+7.3$ & $[3.8,\,10.8]$ \\
\midrule
\multirow{2}{*}{\shortstack[l]{w/o Attention\\Bias}}
& Avg.\ Len. & $+0.195$ & $[0.106,\,0.285]$ \\
& S@5 & $+7.3$ & $[3.8,\,10.8]$ \\
\midrule
\multirow{2}{*}{w/o Validity}
& Avg.\ Len. & $+0.129$ & $[0.039,\,0.219]$ \\
& S@5 & $+2.2$ & $[-1.1,\,5.5]$ \\
\bottomrule
\end{tabular*}
\end{table}

\paragraph{Attention-bias ablation.}
The w/o Attention Bias variant disables mask-derived biases in both retrieval branches, retaining the same frozen visual sources as Full, DA3 validity gating and embeddings, and 104 condition tokens without mask concatenation.

\paragraph{Validity ablation.}
The w/o Validity variant removes only DA3 entity-token gating and validity embeddings. Mask generation and processing, the attention-bias formulation, and the SAM3 branch remain unchanged from Full.

\paragraph{Binary-mask guidance.}
During training and evaluation, we binarize the masks used by Full on the final SAM3 and DA3 source grids as $\mathbf{M}_{\mathrm{bin}}=\mathbb{1}[\mathbf{M}>0.5]$. All other settings match Full, including the finite log-bias, guidance-strength initialization and learning, 104 tokens, and DA3 validity gating and embeddings. Binarization does not change detection status, even when the resulting mask is empty.

\paragraph{Pooling + mask input.}
We concatenate spatial max-pooled and average-pooled features along channels, then append masks aligned to the pooled grids. SAM3 uses a $10\times10$ grid and DA3 an $8\times8$ grid, supplying 100 and 64 condition tokens, respectively (164 in total).

\paragraph{Query retrieval + mask input.}
This variant concatenates soft masks with dense features before source-token projection and removes attention biases, retaining the same predicted masks as Full, DA3 validity gating and embeddings, and 104 condition tokens. Full does not concatenate masks with features.

\subsection{Real-World Execution Sequences}
\label{app:real-world-execution-sequences}

\begin{figure*}[p]
\centering
\includegraphics[width=\linewidth,height=0.88\textheight,keepaspectratio]{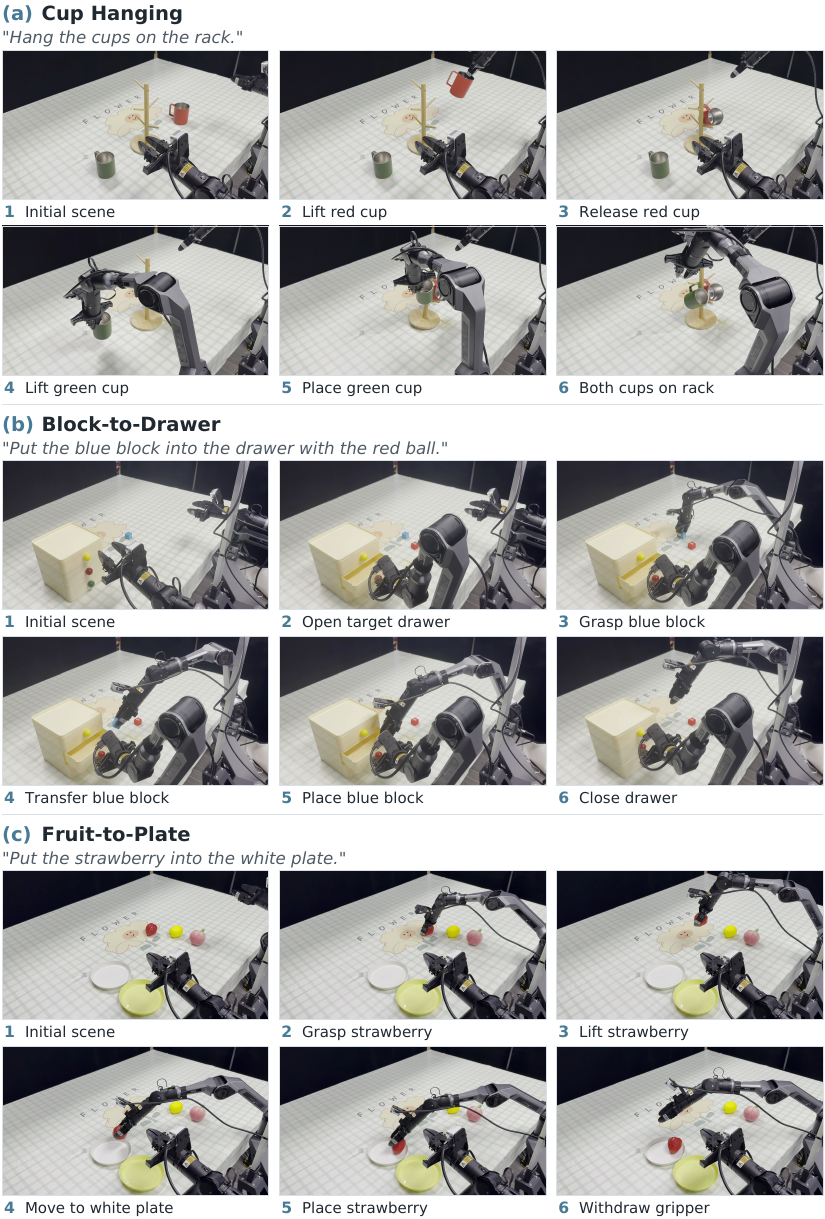}
\caption{In-domain execution sequences on AgileX: Cup Hanging, Block-to-Drawer, and Fruit-to-Plate. Within each task, frames proceed from left to right across the top row, followed by the bottom row. The supplementary video and individual execution clips are available on the \href{\projectpageurl}{project page}.}
\label{fig:real-world-in-domain-sequences}
\end{figure*}

\begin{figure*}[p]
\centering
\includegraphics[width=\linewidth,height=0.88\textheight,keepaspectratio]{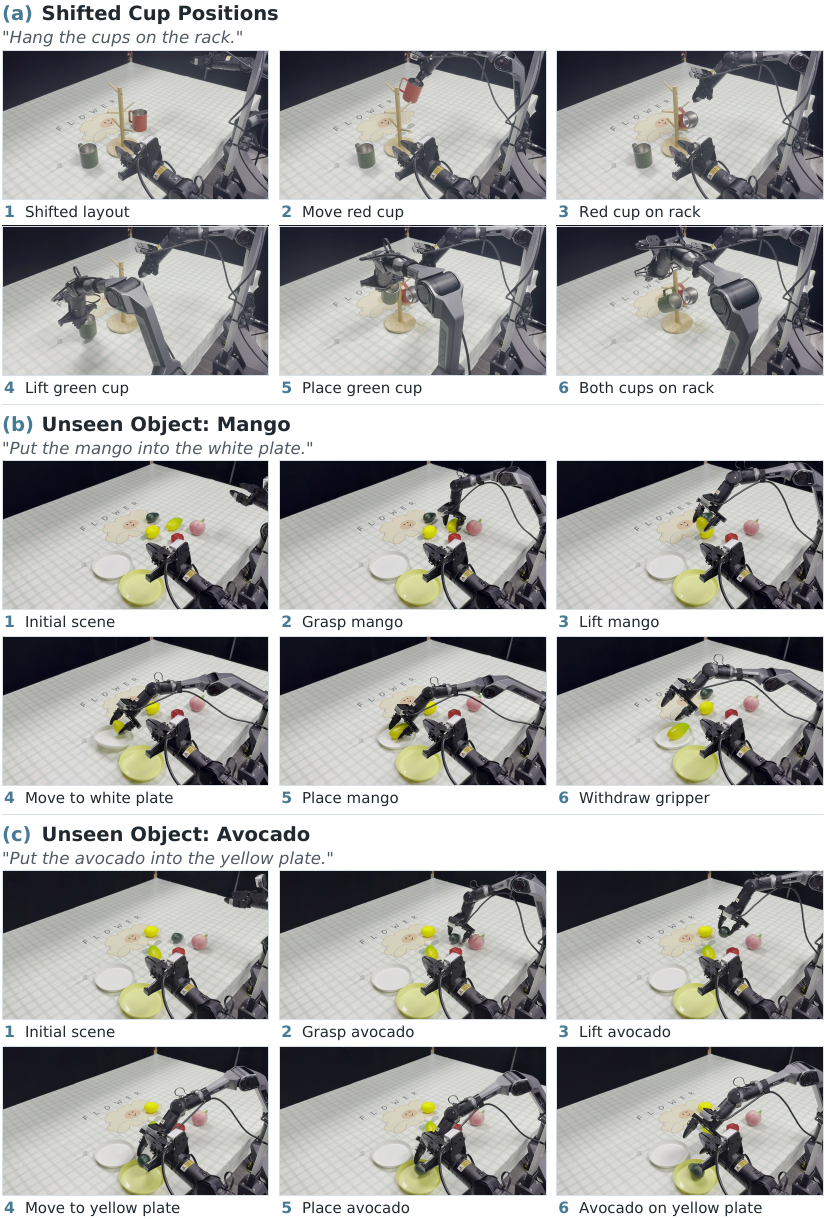}
\caption{Execution sequences with shifted cup positions and unseen fruit categories (mango and avocado). Frames follow the same temporal order as in Figure~\ref{fig:real-world-in-domain-sequences}.}
\label{fig:real-world-generalization-sequences}
\end{figure*}

Figures~\ref{fig:real-world-in-domain-sequences} and~\ref{fig:real-world-generalization-sequences} show six chronological frames per task, with the instruction above each sequence.

\twocolumn[{
\section{Attention Analysis and Visualization}
\label{app:ablation-visualization-details}
\begin{minipage}{\textwidth}
\centering
\captionsetup{hypcap=false}
\captionof{table}{Target attention mass (TAM, \%) on 500 matched CALVIN ABC$\rightarrow$D observations. $\Delta$ is TARGET-VLA minus w/o Guidance, with paired 95\% confidence intervals obtained by resampling task chains. Differences are computed before rounding.}
\label{tab:attention-concentration}
\small
\setlength{\tabcolsep}{5pt}
\renewcommand{\arraystretch}{1.1}
\begin{tabular*}{\linewidth}{@{\extracolsep{\fill}}lcccc@{}}
\toprule
Target region & w/o Guidance & TARGET-VLA & $\Delta$ (pp) & 95\% CI (pp) \\
\midrule
SAM3 combined mask & 30.2 & 78.8 & +48.6 & [44.6, 53.5] \\
DA3 end-effector mask & 8.4 & 74.8 & +66.4 & [63.9, 69.2] \\
DA3 object mask & 7.4 & 76.3 & +69.0 & [65.1, 72.9] \\
\bottomrule
\end{tabular*}
\end{minipage}
\par\vspace{12pt}
}]

\paragraph{Attention extraction and visualization.}
The SAM3 heatmaps visualize cross-attention from the SAM3 queries to the projected SAM3 spatial features. The DA3 heatmaps visualize the first-stage cross-attention from the end-effector and object queries to the shared DA3 source tokens. For display, the two DA3 entity maps are smoothed and normalized separately, then combined with equal weight. Each displayed map is independently normalized, upsampled, and overlaid on the observation, with blue-to-red colors indicating increasing relative attention. Colors therefore describe the spatial pattern within each map rather than absolute attention magnitudes across panels. The same rendering procedure is applied to both variants, while quantitative statistics use the unprocessed attention probabilities and evaluate the DA3 entity maps separately.

\paragraph{Quantitative attention analysis.}
We randomly select 12 task chains from the CALVIN ABC$\rightarrow$D evaluation of TARGET-VLA, then randomly sample 500 observations from these chains, covering 25 task types. Neither selection stage filters for successful trajectories or segments. The robot state, language instruction, and camera observations are held fixed when running w/o Guidance offline, yielding paired attention maps. This comparison measures attention allocation on states visited by TARGET-VLA. The target masks are the same soft masks used for retrieval guidance.

For a spatial attention map, let $a_p$ denote the attention weight at position $p$, normalized such that $\sum_{p=1}^{P}a_p=1$, and let $m_p\in[0,1]$ denote the corresponding soft target mask. We define target attention mass (TAM) as
\begin{equation}
    \operatorname{TAM}=\sum_{p=1}^{P} a_p m_p,
    \label{eq:target-attention-mass}
\end{equation}
where $P$ is the number of spatial positions. TAM lies in $[0,1]$ and measures attention weighted by the soft target mask. For a binary mask, it is the total attention mass inside the masked region. For SAM3, the target is the combined mask $\mathbf{M}_{\mathrm{sam3}}=\max(\mathbf{M}_{\mathrm{eef}},\mathbf{M}_{\mathrm{obj}})$ used for retrieval guidance. For DA3, the end-effector and object retrieval maps are evaluated against their respective masks. We first average TAM over the layer, head, and query dimensions within each observation and then average over the 500 observations. Table~\ref{tab:attention-concentration} reports $100\times\operatorname{TAM}$ as a percentage.

We compare TAM on matched observations with the same target masks. Because absolute TAM depends on mask size and softness, we interpret paired changes as attention redistribution. For the 95\% percentile intervals in Table~\ref{tab:attention-concentration}, we jointly resample the 12 task chains as clusters 10,000 times (seed 2027), retaining all observations from each sampled chain and computing the observation-weighted mean difference. These intervals account for within-chain grouping in this sample, but not variability across training runs.

TARGET-VLA has higher TAM in all three comparisons, with paired increases of 48.6--69.0 percentage points and all three cluster-bootstrap intervals above zero. Because the guidance masks also define the measurement targets, these results quantify attention redistribution toward the prompted regions rather than independently establishing the action relevance of the retrieved features. Table~\ref{tab:calvin-ablation} and Figure~\ref{fig:real-world-ablation} provide the corresponding task-performance evidence.

\paragraph{Consistency across observations.}
For nonempty masks, Full increases TAM in 496 of 499 SAM3 cases and all 484 DA3 end-effector and 458 DA3 object cases. The remaining three nonempty SAM3 cases show decreases, while empty masks yield zero TAM for both models. These descriptive counts do not treat captures from the same chain as independent trials.

\paragraph{Additional qualitative results.}
Figures~\ref{fig:additional-attention-1} and~\ref{fig:additional-attention-2} show ten paired examples, including Figure~\ref{fig:retrieval-tam}. Each row compares both models on the same observation, with separate SAM3 and DA3 maps and the instruction below.

\newcommand{\attentiongalleryheader}{%
  \noindent\makebox[0.2\linewidth]{\scriptsize\bfseries Input}%
  \makebox[0.2\linewidth]{\scriptsize\bfseries w/o Guidance: SAM3}%
  \makebox[0.2\linewidth]{\scriptsize\bfseries w/o Guidance: DA3}%
  \makebox[0.2\linewidth]{\scriptsize\bfseries TARGET-VLA: SAM3}%
  \makebox[0.2\linewidth]{\scriptsize\bfseries TARGET-VLA: DA3}\par\smallskip}
\newcommand{\attentiongalleryrow}[4]{%
  \noindent\includegraphics[width=\linewidth,viewport=0 #2 2500 #3,clip]{#1}\par
  {\raggedright\small\textbf{Instruction:} ``#4''\par}\medskip}

\begin{figure*}[p]
\centering
\attentiongalleryheader
\attentiongalleryrow{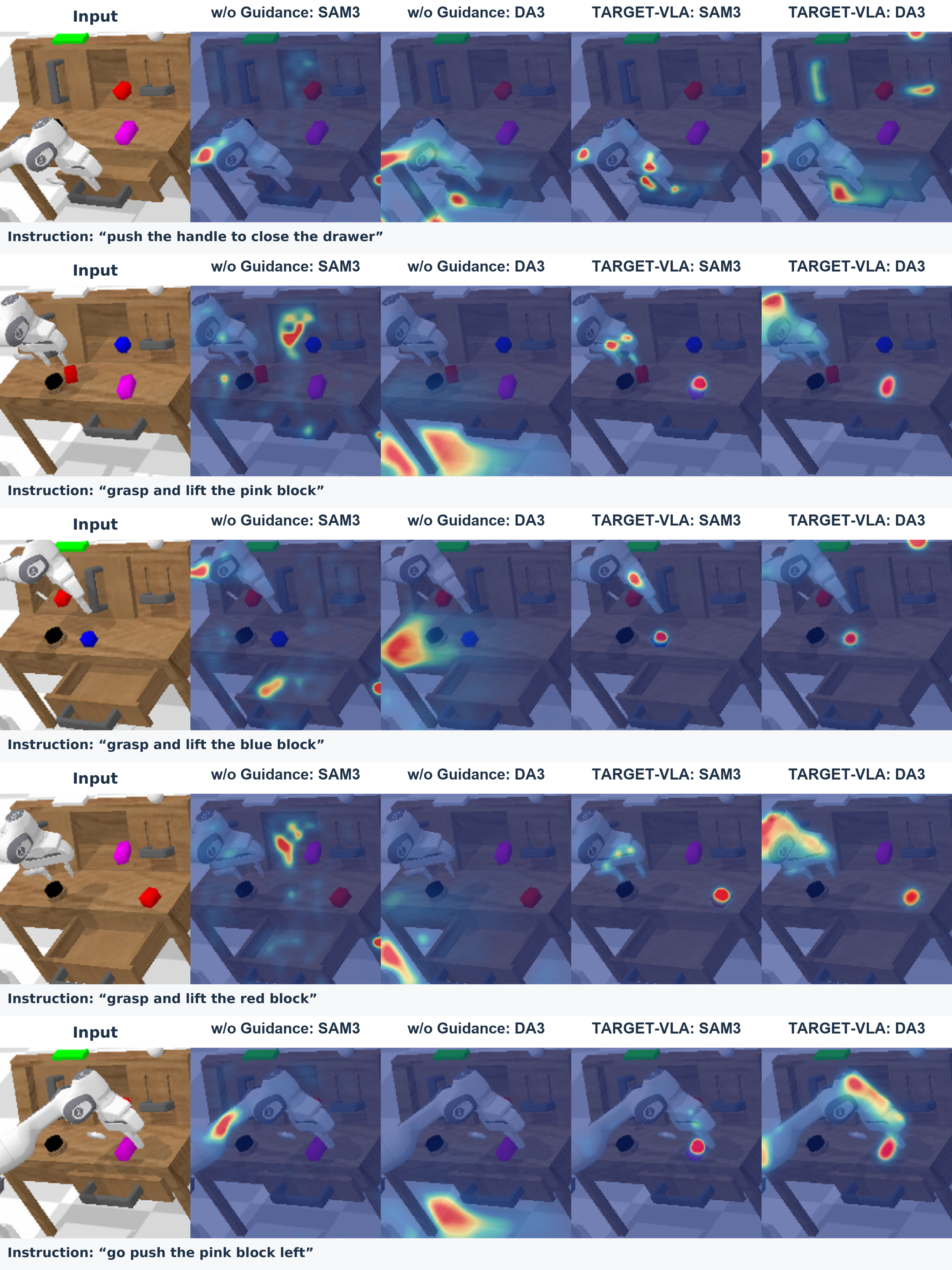}{2751}{3251}{push the handle to close the drawer}
\attentiongalleryrow{figures/attention_analysis/qualitative_selected_01.png}{2084}{2584}{grasp and lift the pink block}
\attentiongalleryrow{figures/attention_analysis/qualitative_selected_01.png}{1417}{1917}{grasp and lift the blue block}
\attentiongalleryrow{figures/attention_analysis/qualitative_selected_01.png}{750}{1250}{grasp and lift the red block}
\attentiongalleryrow{figures/attention_analysis/qualitative_selected_01.png}{83}{583}{go push the pink block left}
\caption{Paired query-to-feature attention on CALVIN ABC$\rightarrow$D (examples 1--5). Colors show independently normalized attention within each map, from blue (low) to red (high).}
\label{fig:additional-attention-1}
\end{figure*}

\begin{figure*}[p]
\centering
\attentiongalleryheader
\attentiongalleryrow{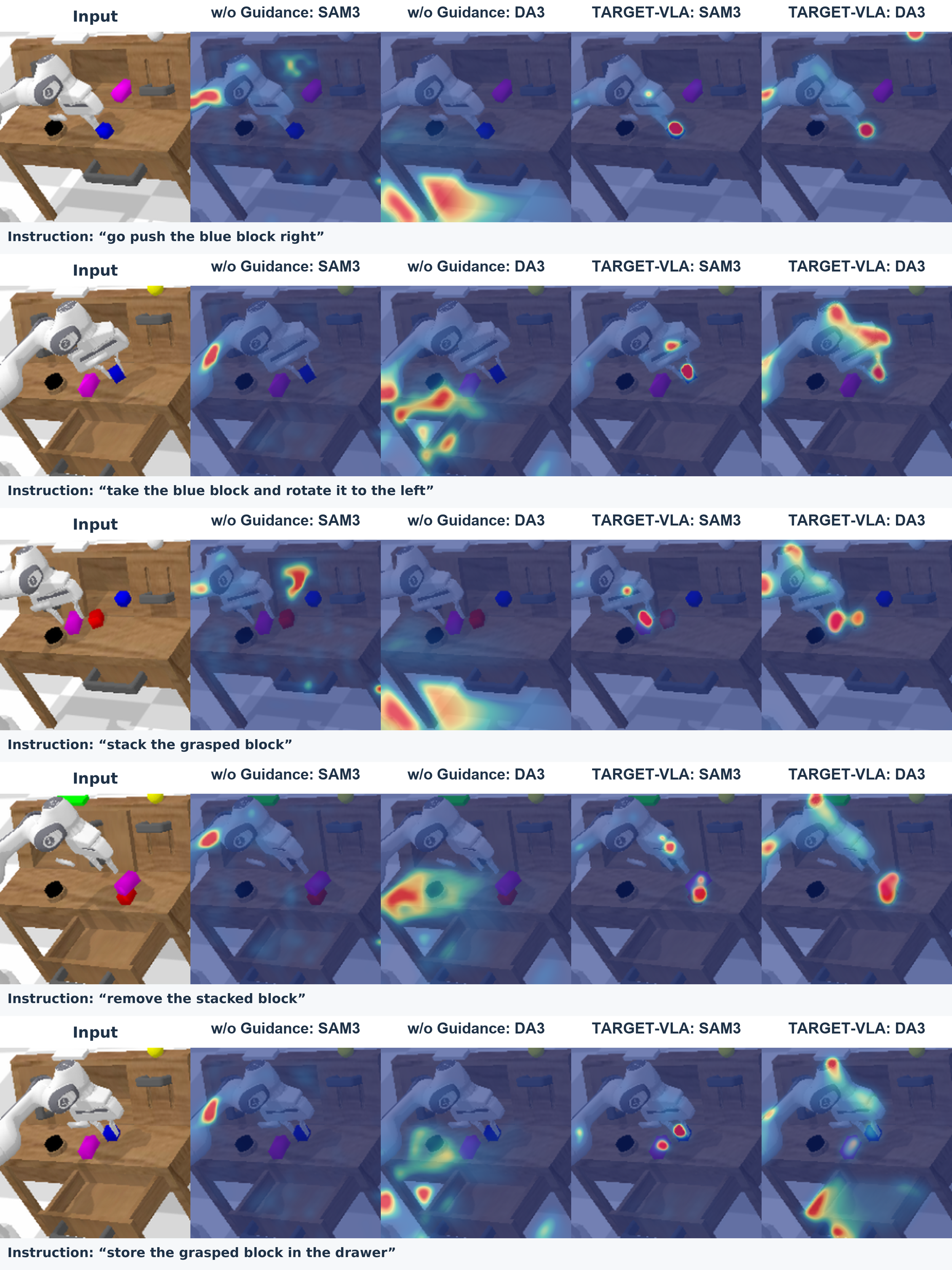}{2751}{3251}{go push the blue block right}
\attentiongalleryrow{figures/attention_analysis/qualitative_selected_02.png}{2084}{2584}{take the blue block and rotate it to the left}
\attentiongalleryrow{figures/attention_analysis/qualitative_selected_02.png}{1417}{1917}{stack the grasped block}
\attentiongalleryrow{figures/attention_analysis/qualitative_selected_02.png}{750}{1250}{remove the stacked block}
\attentiongalleryrow{figures/attention_analysis/qualitative_selected_02.png}{83}{583}{store the grasped block in the drawer}
\caption{Paired query-to-feature attention on CALVIN ABC$\rightarrow$D (examples 6--10), using the same normalization and color scale as Figure~\ref{fig:additional-attention-1}.}
\label{fig:additional-attention-2}
\end{figure*}

\end{document}